\pdfoutput=1
\documentclass[letterpaper]{article} % DO NOT CHANGE THIS
\usepackage{aaai2027}  % DO NOT CHANGE THIS
\nocopyright
\usepackage[hyphens]{url}  % DO NOT CHANGE THIS
\usepackage{graphicx} % DO NOT CHANGE THIS
\usepackage{natbib}  % DO NOT CHANGE THIS AND DO NOT ADD ANY OPTIONS TO IT
\usepackage{caption} % DO NOT CHANGE THIS AND DO NOT ADD ANY OPTIONS TO IT
\usepackage{booktabs}
\usepackage{amsmath}
\usepackage{amssymb}
\title{Lattice-Aware Evidence Fusion for Robust Event-Based Visible-Infrared Perception}
\author{
    Bingrui Guo\textsuperscript{\rm 1,2},
    Hanwen Liang\textsuperscript{\rm 1},
    Wenxuan Liu\textsuperscript{\rm 1,2},
    Zhaofei Yu\textsuperscript{\rm 3}\corresponding,
    Tiejun Huang\textsuperscript{\rm 1,2}
}
\affiliations{
    \textsuperscript{\rm 1}School of Computer Science, Peking University\\
    \textsuperscript{\rm 2}State Key Laboratory for Multimedia Information Processing, Peking University\\
    \textsuperscript{\rm 3}Institute for Artificial Intelligence, Peking University\\
    bguo9894@stu.pku.edu.cn, lianghanwen@whut.edu.cn, \{liuwx66, yuzf12, tjhuang\}@pku.edu.cn
}

\begin{document}

\maketitle

\begin{abstract}
Event-based visible-infrared fusion must preserve motion-sensitive structure and thermal targets under heterogeneous event and infrared corruptions. Existing transformer and mutual-information fusion composes modality features implicitly without explicit spatial gating or distinct roles for shared and complementary cues. We present Lattice-Aware Complementary Evidence Fusion (LACE), a lattice-inspired explicit evidence-composition replacement for EVIF's final fusion stage. Across scales, Bounded Evidence Projection maps aligned features to bounded evidence, Joint Spatial Gating predicts conservative spatial gates, and Soft Meet (Common Evidence) plus reliability-weighted Soft Join (Reliable Union Evidence) compose shared and complementary features. The shifted operators are symmetric and idempotent by construction (zero gradient), while weak lattice residuals encourage absorption, boundedness, and partial-order consistency, and expose gates, meet, and join maps for inspection. Evaluated at fixed Epoch~80 over three independent seeds on all 4,863 held-out frames from a KAIST-derived 25/4/12 split with shared frozen upstream networks, LACE reduces CE relative to EVIF by 2.6\% (clean), 3.2\% (event average), and 4.3\% (IR average), and improves \(Q_{CB}\) (+0.7\% to +1.4\%), MI, and SSIM while keeping AG within 0.4\% (2.8843 vs.\ 2.8966 clean), using 129,966 active fusion parameters (vs.\ 2,951,276) and 37.9\% lower median RTX~5090 latency (550.34 vs.\ 886.22~ms). Parameter-matched simple controls remain closely competitive; independent ablations show that fixing spatial gates degrades all six metrics across every group, removing the union path harms CE, MI, and SSIM most strongly, and the weak active lattice regularizer contributes negligibly to final metrics.
\end{abstract}

\begin{links}
    \link{Code \& Extended}{https://github.com/bguo9894/LACE}
    \link{Models}{https://huggingface.co/bguo9894/LACE}
\end{links}

\section{Introduction}

Visible-infrared fusion seeks to combine visible structure with illumination-invariant thermal saliency \cite{ma2019survey}. Event cameras further provide low-latency brightness changes that recover motion-sensitive boundaries when frame observations are degraded \cite{rebecq2021e2vid}. EVIF couples Event Reconstruction, Event-Guided IR Deblurring, and visible-infrared fusion, establishing a strong event-based fusion baseline \cite{geng2024evif}. However, better upstream features do not by themselves determine which local responses should be trusted, shared, or preserved as complementary information. This leads to the core question of this paper: \emph{how can event-visible and infrared evidence be fused consistently when their reliability changes across modalities and spatial locations?}

\begin{figure}[t]
\centering
\includegraphics[width=\columnwidth]{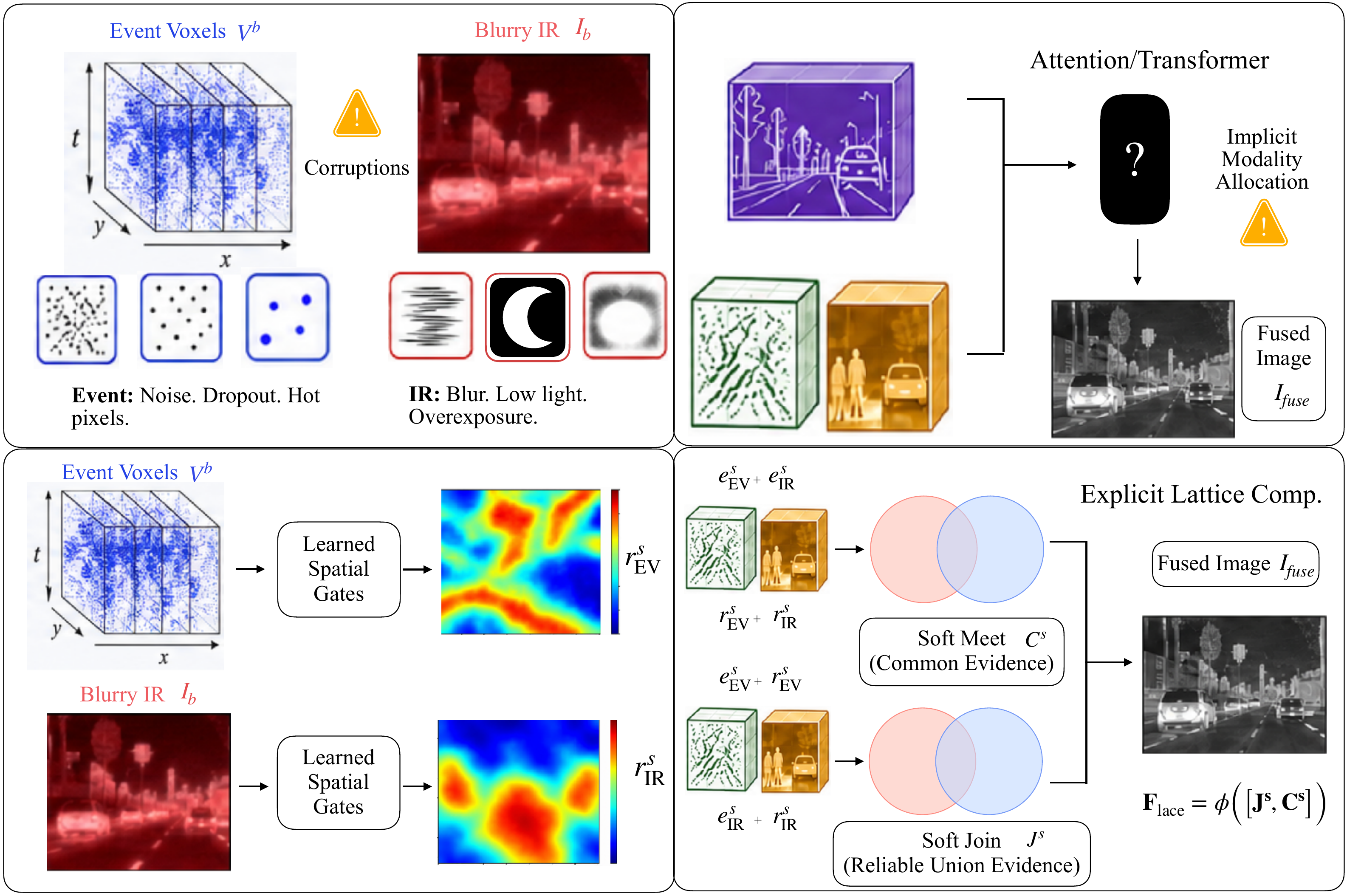}
\caption{Motivation for LACE. Corruptions create unequal input reliability, while Attention/Transformer fusion produces an implicit allocation of modality contributions. LACE instead combines learned spatial gates with lattice-inspired explicit evidence composition through Soft Meet (Common Evidence) and Soft Join (Reliable Union Evidence).}
\label{fig:lace_motivation}
\end{figure}

Figure~\ref{fig:lace_motivation} identifies two distinct problems. The first is heterogeneous input corruption. The event stream is perturbed by \emph{event-voxel entry dropout}, \emph{Gaussian event noise}, and \emph{hot pixels}, whereas the infrared input is degraded by \emph{infrared blur}, \emph{infrared low light}, and \emph{infrared overexposure}. Their locations and severities vary independently, so equal trust or a global confidence score can propagate a locally corrupted response even when the other modality remains informative. LACE addresses this problem through Joint Spatial Gating: paired spatial gates regulate where each modality influences fusion, while a nonzero floor prevents either stream from being completely suppressed; these gates act as learned spatial weights rather than calibrated probabilities. This mechanism motivates our robustness evaluation with fixed checkpoints and corruption-specific input perturbations.

The second problem is the lack of \emph{evidence-composition consistency}. Existing state-of-the-art fusion commonly relies on Attention/Transformer interaction and global information objectives. In EVIF, this yields an implicit allocation of modality contributions that mixes useful and corrupted activations without assigning stable roles to agreement and complementarity. LACE instead maps aligned event-visible and infrared features into bounded evidence and performs lattice-inspired explicit evidence composition. Soft Meet (Common Evidence) extracts jointly supported structure, whereas Soft Join (Reliable Union Evidence) preserves reliable modality-specific texture and thermal cues. The shifted operators are symmetric and idempotent by construction (zero optimization gradient), while weak lattice residuals encourage absorption, boundedness, and partial-order consistency. Because finite smoothing lacks general associativity and the two branches apply gating in different orders, these rules provide an inspectable lattice-inspired decomposition rather than a strict lattice guarantee on the decoded image.

The two solutions remain complementary but independently testable. Joint Spatial Gating applies spatial weighting, whereas lattice-inspired composition defines how common and reliable union evidence are combined. We evaluate \emph{event-voxel entry dropout}, \emph{Gaussian event noise}, \emph{hot pixels}, \emph{infrared blur}, \emph{infrared low light}, and \emph{infrared overexposure} on 4,863 held-out frames without retraining alongside parameter-matched simple controls across three seeds. Independent from-scratch ablations isolate the effects of spatial gates, the meet and join decoder paths, and lattice regularization.

Our contributions are summarized as follows:
\begin{itemize}
    \item We identify two distinct limitations in event-visible and infrared fusion: heterogeneous input corruptions undermine local reliability, while an implicit allocation of modality contributions lacks \emph{evidence-composition consistency}.
    \item We propose LACE, which combines Joint Spatial Gating with lattice-inspired explicit evidence composition using Soft Meet (Common Evidence) and Soft Join (Reliable Union Evidence).
    \item We compare fixed Epoch-80 EVIF, LACE, and parameter-matched simple controls under controlled event and infrared corruptions on 4,863 held-out frames across three seeds, with independent ablations isolating gating, composition paths, and lattice regularization.
\end{itemize}

\begin{figure*}[t]
\centering
\includegraphics[width=\textwidth]{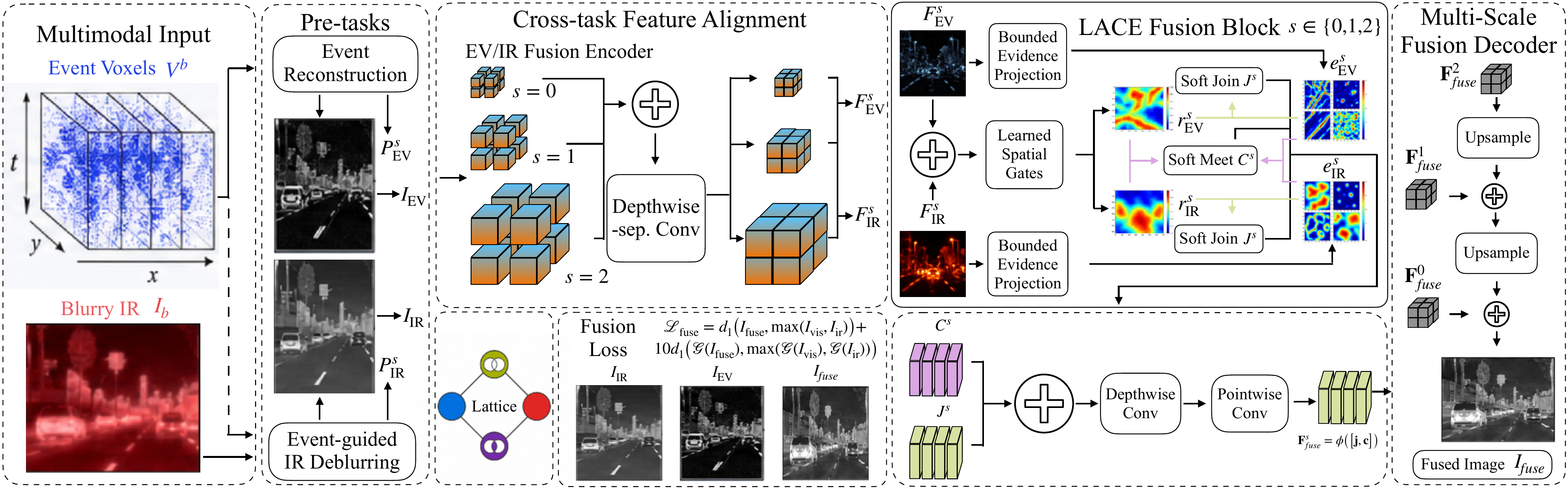}
\caption{Overview of LACE. Event Reconstruction and Event-Guided IR Deblurring feed three-scale Cross-Task Feature Alignment. Bounded Evidence Projection and Joint Spatial Gating (producing learned spatial gates $R_{\mathrm{evt}}^s, R_{\mathrm{ir}}^s$) precede lattice-inspired Soft Meet \(C^s\) and Soft Join \(J^s\); the decoder outputs \(I_{\mathrm{fuse}}\) under fusion and lattice-consistency objectives.}
\label{fig:lace_overview}
\end{figure*}

\section{Related Work}

\subsection{Infrared and Event Fusion}
Events provide temporally precise boundary changes that complement infrared appearance under motion and difficult illumination \cite{wang2024evinr,kim2024reled}. EFNet shows that event-image cross-modal attention can recover structures lost to motion blur \cite{sun2022efnet,sun2024motionaware,yang2024latency,zhu2025separation,xue2026gaussian,cho2026unpaired}, while MS-EVS demonstrates the value of visible and near-infrared multispectral events for robust perception \cite{himmi2024msevs}. Beyond pixel-level restoration, brain-inspired multimodal spiking architectures have also been explored for cross-modal representation alignment \cite{Zong_2026_CVPR}. EVIF is the closest work to our setting: it combines Event Reconstruction, Event-Guided IR Deblurring, and final visible-infrared fusion through cross-task enhancement, Attention/Transformer filtering, and bi-level mutual-information objectives \cite{geng2024evif}. However, its final fusion stage does not explicitly distinguish locally gated responses, jointly supported evidence, and modality-complementary evidence. LACE follows the upstream EVIF tasks and replaces only this fusion mechanism.

\subsection{Infrared-Visible Fusion under Corruption}
Infrared-visible fusion combines thermal targets with visible texture. Decomposition and high-order interaction methods preserve shared and modality-specific information \cite{zhao2020didfuse,zhao2023cddfuse,zheng2024ship}, while semantic or task supervision improves perceptual utility \cite{tang2022seafusion,liu2022tardal,wu2025sage}. MoE-Fusion dynamically selects local-to-global experts under lighting variation \cite{cao2023moefusion}; intervention-stable learning and RegionFuse address unstable or region-dependent representations \cite{wang2026intervention,xia2026regionfuse}; dictionary-guided inference handles a completely missing infrared modality \cite{zhang2026missing}. These methods improve adaptation to global, regional, or absent inputs, but the event-voxel and infrared corruptions studied here can fail independently at different spatial locations. Fusion must therefore regulate where each source contributes before composing its surviving evidence.

\subsection{Objective- and Task-Aware Fusion}
Fusion objectives span adversarial and task-driven losses, discriminative optimization, and low-level task interaction \cite{ma2019fusiongan,bai2025tdfusion,liu2025dcevo,cheng2025gifnet}. Physical priors, closed-loop adaptation, joint registration, and human-aligned evaluation further broaden supervision \cite{jiang2026phyfusion,yang2026customized,bian2026fusionregister,liu2026human}; LACE instead structures how common and union evidence are composed.

\subsection{Reliability-Aware and Structured Fusion}
Reliability-aware fusion regulates feature importance through dynamic gates, regional weighting, source-image attention, or source-aware preservation \cite{cao2023moefusion,wang2025sourceattention,xia2026regionfuse,li2026unifusion}. Decomposition methods instead separate common and modality-specific content \cite{zhao2020didfuse,zhao2023cddfuse}. Although complementary, these directions do not define how gating and content roles should interact: an implicit Attention/Transformer mixture can still produce an implicit allocation of modality contributions without an inspectable composition rule or \emph{evidence-composition consistency}. LACE connects Joint Spatial Gating with lattice-inspired explicit evidence composition in a bounded evidence space. Soft Meet extracts Common Evidence, Soft Join retains Reliable Union Evidence, and lattice-inspired residuals encourage consistency; each component is exposed for corruption analysis and independent ablation.

\section{Methodology}

\subsection{Problem Formulation}

The model receives a blurry infrared frame \(I_{\mathrm{ir}}^{b}\), an exposure-aligned event voxel \(V^{b}\), current event voxels \(\{V_t\}_{t=1}^{K}\), and preceding warm-up voxels \(\{V_j^{-}\}_{j=1}^{M}\). Positive and negative events are accumulated separately into five temporal bins, producing ten-channel event voxels. In the implemented data path, seven uniformly spaced exposure timestamps define \(K=6\) current intervals. The warm-up interval spans \(H_{\mathrm{prev}}=3\) preceding frames and is divided into \(M=7H_{\mathrm{prev}}=21\) voxels. Before entering the network, each blurry infrared sample is normalized according to Equation~\eqref{eq:ir-normalization}:
\begin{equation}
    \widehat{I}_{\mathrm{ir}}^{b}
    =
    \frac{
    I_{\mathrm{ir}}^{b}-\min(I_{\mathrm{ir}}^{b})
    }{
    \max(I_{\mathrm{ir}}^{b})-\min(I_{\mathrm{ir}}^{b})+10^{-6}
    },
\label{eq:ir-normalization}
\end{equation}
where the extrema are computed over all pixels of that sample. The complete mapping is given by Equation~\eqref{eq:full-mapping}:
\begin{equation}
    I_{\mathrm{fuse}}
    =
    \mathcal{F}_{\Theta}
    \left(
    \widehat{I}_{\mathrm{ir}}^{b},
    V^{b},
    \{V_t\}_{t=1}^{K},
    \{V_j^{-}\}_{j=1}^{M}
    \right).
\label{eq:full-mapping}
\end{equation}
The framework contains frozen Event Reconstruction and Event-Guided IR Deblurring stages, trainable Cross-Task Feature Alignment, three scale-specific LACE Fusion Blocks, and a trainable Multi-Scale Fusion Decoder.

\subsection{Event Reconstruction}

The Event Reconstruction network first processes the warm-up voxels to initialize its temporal states and then reconstructs the events associated with the current infrared exposure using an E2VID-style recurrent architecture \cite{rebecq2021e2vid}. The middle reconstruction is retained as the event-reconstructed visible image \(I_{\mathrm{vis}}\). Multi-scale decoder features from the same time step form the visible fusion context \(\{P_{\mathrm{vis}}^s\}\), while encoder features from the last warm-up step and all current steps form temporal sequences \(\{T^s\}\):
\begin{equation}
    \left(
    I_{\mathrm{vis}},
    \{P_{\mathrm{vis}}^s\},
    \{T^s\}
    \right)
    =
    \mathcal{R}
    \left(
    \{V_j^{-}\}_{j=1}^{M},
    \{V_t\}_{t=1}^{K}
    \right).
\label{eq:event-reconstruction}
\end{equation}
This stage is executed without gradient tracking during fusion training.

\subsection{Event-Guided IR Deblurring}

Forward and backward ConvLSTM encoders summarize each temporal sequence \(T^s\). In parallel, the EFNet event branch extracts exposure-aligned features from \(V^b\) \cite{sun2022efnet}. Cross-task channel attention combines the bidirectional reconstruction features with the EFNet event features, and the merged representation guides the infrared image branch \cite{geng2024evif,lopes2023cross}. We summarize this frozen deblurring stage as
\begin{equation}
    \left(
    I_{\mathrm{ir}},
    \{P_{\mathrm{ir}}^s\}
    \right)
    =
    \mathcal{D}_{\mathrm{ir}}
    \left(
    \widehat{I}_{\mathrm{ir}}^{b},
    V^b,
    \{T^s\}
    \right),
\label{eq:ir-restoration}
\end{equation}
where \(I_{\mathrm{ir}}\) is the deblurred infrared image and \(\{P_{\mathrm{ir}}^s\}\) are its decoder features.

\subsection{Cross-Task Feature Alignment}

The event-reconstructed visible and deblurred infrared images are converted to one channel when necessary and processed by separate visible and infrared Fusion Encoders. Convolutional feature extraction is well established in infrared-visible fusion \cite{li2019densefuse}; our alignment uses \(S=3\) scales, indexed by \(s\in\{0,1,2\}\), with \(8\), \(16\), and \(32\) channels. At each scale, the image-domain feature is concatenated with the corresponding frozen upstream context and aligned by a depthwise separable convolution:
\begin{equation}
    F_m^s
    =
    \mathcal{A}_m^s
    \left(
    [\mathcal{C}_m^s(I_m);P_m^{S-1-s}]
    \right),
    \qquad
    m\in\{\mathrm{ir},\mathrm{vis}\}.
\label{eq:cross-modal-features}
\end{equation}
Here, \(\mathcal{C}_m^s\) denotes the modality-specific Fusion Encoder, \(\mathcal{A}_m^s\) denotes Cross-Task Feature Alignment, and the semicolon denotes channel-wise concatenation. The reversed context index matches coarse-to-fine decoder features to fine-to-coarse fusion features. The resulting \(\{F_{\mathrm{ir}}^s,F_{\mathrm{vis}}^s\}\) are the direct inputs to LACE.

\subsection{LACE Fusion Block}

\paragraph{Bounded Evidence Projection and Joint Spatial Gating.}
At each scale \(s\), a separate LACE block projects the aligned modality features into bounded evidence:
\begin{equation}
    E_m^s=
    \sigma(W_{e,m}^s*F_m^s+b_{e,m}^s),
    \qquad m\in\{\mathrm{ir},\mathrm{vis}\},
\label{eq:evidence-projection}
\end{equation}
where \(W_{e,m}^s\) is a \(1\times1\) convolution, \(*\) denotes convolution, and \(\sigma\) is sigmoid. Joint Spatial Gating predicts two modality-specific spatial gates jointly from both raw aligned features. The implemented two-layer head is
\begin{equation}
    H_r^s=
    \phi
    \left(
    W_{r,3\times3}^s*[F_{\mathrm{ir}}^s;F_{\mathrm{vis}}^s]
    +b_{r,3\times3}^s
    \right),
\label{eq:reliability-hidden}
\end{equation}
\begin{equation}
    [Q_{\mathrm{ir}}^s,Q_{\mathrm{vis}}^s]
    =
    \sigma
    \left(
    W_{r,1\times1}^s*H_r^s+b_{r,1\times1}^s
    \right).
\label{eq:reliability-logits}
\end{equation}
Here, \(\phi=\mathrm{ReLU}\). The preliminary gate responses \(Q_m^s\) have shape \(B\times1\times H_s\times W_s\). The bounded spatial gates used in fusion are
\begin{equation}
    R_m^s=\rho+(1-\rho)Q_m^s.
\label{eq:reliability-floor}
\end{equation}
We use \(\rho=0.70\) and initialize \(b_{r,1\times1}^s=2.0\). Consequently, \(R_m^s\) begins near a trust-preserving state and cannot scale either modality below \(0.70\) of its projected evidence, while retaining spatial freedom to modulate responses under the fusion objective. Each single-channel \(R_m^s\) is broadcast along the channel dimension when applied to \(E_m^s\in\mathbb{R}^{B\times C_s\times H_s\times W_s}\). These learned spatial gates are trained indirectly through the fusion loss rather than calibrated probabilities.

\begin{figure}[t]
\centering
\includegraphics[width=\columnwidth]{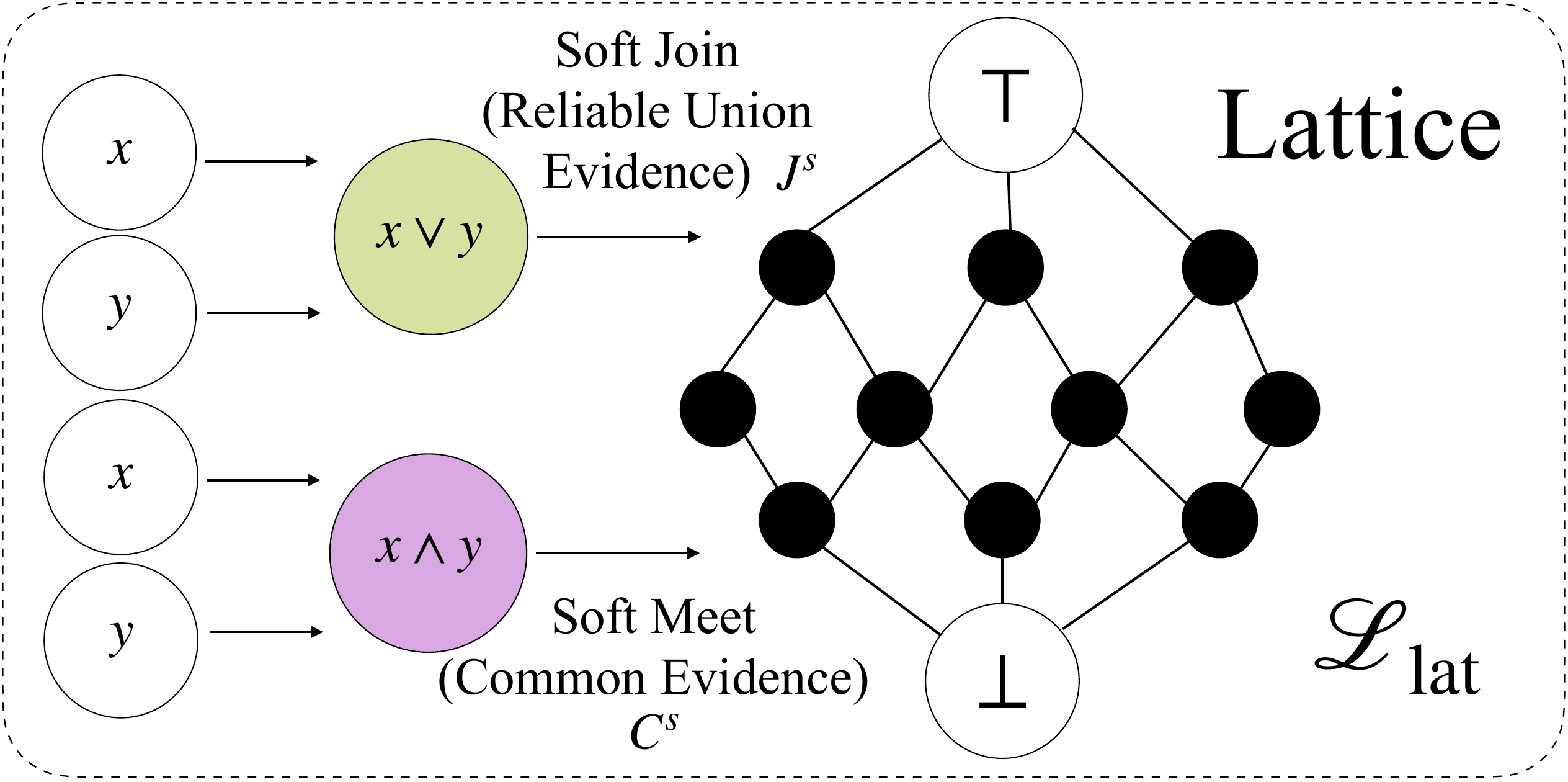}
\caption{Lattice-inspired illustration of LACE. Soft Meet extracts Common Evidence, while Soft Join forms Reliable Union Evidence; their gated implementations follow Equations~\eqref{eq:weighted-evidence}--\eqref{eq:complementary-evidence} with distinct input transforms. \(L_{\mathrm{lat}}\) encourages approximate lattice relationships at finite \(\tau\).}
\label{fig:lattice_theory}
\end{figure}

\paragraph{Explicit Lattice-Inspired Composition.}
Inspired by the meet and join operations of classical lattice theory \cite{birkhoff1967lattice}, Explicit Lattice-Inspired Composition uses differentiable smooth approximations to separate Common Evidence from Reliable Union Evidence. Figure~\ref{fig:lattice_theory} visualizes the lattice-inspired diagram behind Soft Meet and Soft Join. For element-wise tensors \(x\) and \(y\),
\begin{equation}
    x\wedge_{\tau}y
    =
    \frac{1}{2}
    \left(
    x+y-\sqrt{(x-y)^2+\tau^2}+\tau
    \right),
\label{eq:soft-meet}
\end{equation}
\begin{equation}
    x\vee_{\tau}y
    =
    \frac{1}{2}
    \left(
    x+y+\sqrt{(x-y)^2+\tau^2}-\tau
    \right),
\label{eq:soft-join}
\end{equation}
with \(\tau=10^{-3}\). Equations~\eqref{eq:soft-meet} and~\eqref{eq:soft-join} are symmetric, so
\begin{equation}
    x\wedge_{\tau}y=y\wedge_{\tau}x,
    \qquad
    x\vee_{\tau}y=y\vee_{\tau}x,
\label{eq:commutativity}
\end{equation}
without requiring an additional commutativity loss. Writing \(a=\min(x,y)\) and \(b=\max(x,y)\), the shifted smooth operators satisfy
\begin{equation}
    a
    \leq
    x\wedge_{\tau}y
    \leq
    a+\frac{\tau}{2},
    \qquad
    b-\frac{\tau}{2}
    \leq
    x\vee_{\tau}y
    \leq
    b.
\label{eq:smooth-bounds}
\end{equation}
Equation~\eqref{eq:smooth-bounds} shows that they are inward smooth approximations rather than strict lower and upper bounds, and at finite \(\tau>0\) they carry no general associativity guarantee. The additive shifts also make idempotency exact:
\begin{equation}
    x\wedge_{\tau}x=x,
    \qquad
    x\vee_{\tau}x=x,
\label{eq:idempotency}
\end{equation}
thus contributing zero optimization gradient.

Gated modality evidence is
\begin{equation}
    \bar{E}_m^s=E_m^s\odot R_m^s,
\label{eq:weighted-evidence}
\end{equation}
where \(\odot\) denotes element-wise multiplication.
The Soft Meet (Common Evidence) branch combines evidence agreement and spatial-gate agreement:
\begin{equation}
    C^s=
    (E_{\mathrm{ir}}^s\wedge_{\tau}E_{\mathrm{vis}}^s)
    \odot
    (R_{\mathrm{ir}}^s\wedge_{\tau}R_{\mathrm{vis}}^s).
\label{eq:common-evidence}
\end{equation}
The Soft Join (Reliable Union Evidence) branch joins the two gated evidence maps:
\begin{equation}
    J^s=
    \bar{E}_{\mathrm{ir}}^s
    \vee_{\tau}
    \bar{E}_{\mathrm{vis}}^s.
\label{eq:complementary-evidence}
\end{equation}
Because Equation~\eqref{eq:common-evidence} applies meet before multiplying spatial gates whereas Equation~\eqref{eq:complementary-evidence} multiplies before joining, \(C^s\) and \(J^s\) operate under distinct input transforms rather than acting as a strict algebraic meet/join pair on one input pair. Equations~\eqref{eq:common-evidence} and~\eqref{eq:complementary-evidence} thus form \(C^s\) as a conservative agreement map while \(J^s\) retains stronger gated modality-specific responses. Full formulation details are provided in Appendix~B.

\begin{table*}[t]
\centering
\small
\setlength{\tabcolsep}{3.5pt}
\begin{tabular}{llcccccc}
\toprule
Condition & Method & CE \(\downarrow\) & EN \(\uparrow\) & MI \(\uparrow\) & AG \(\uparrow\) & SSIM \(\uparrow\) & \(Q_{CB}\) \(\uparrow\) \\
\midrule
Clean & EVIF & 3.4730\({\pm}\)0.0460 & \textbf{7.2443}\({\pm}\)0.0075 & 1.8403\({\pm}\)0.0016 & \textbf{2.8966}\({\pm}\)0.0190 & 1.0670\({\pm}\)0.0052 & 0.3720\({\pm}\)0.0024 \\
Clean & LACE & \textbf{3.3828}\({\pm}\)0.0944 & \textbf{7.2443}\({\pm}\)0.0019 & \textbf{1.8451}\({\pm}\)0.0232 & 2.8843\({\pm}\)0.0219 & \textbf{1.0685}\({\pm}\)0.0089 & \textbf{0.3747}\({\pm}\)0.0016 \\
\midrule
Evt.\ drop. & EVIF & 3.6062\({\pm}\)0.0439 & 7.2210\({\pm}\)0.0064 & 1.8386\({\pm}\)0.0020 & \textbf{2.6453}\({\pm}\)0.0216 & 1.0607\({\pm}\)0.0052 & 0.3514\({\pm}\)0.0029 \\
Evt.\ drop. & LACE & \textbf{3.5117}\({\pm}\)0.0945 & \textbf{7.2227}\({\pm}\)0.0012 & \textbf{1.8432}\({\pm}\)0.0226 & 2.6308\({\pm}\)0.0238 & \textbf{1.0623}\({\pm}\)0.0090 & \textbf{0.3548}\({\pm}\)0.0016 \\
Evt.\ noise & EVIF & 3.2915\({\pm}\)0.0568 & 7.0050\({\pm}\)0.0186 & 1.7389\({\pm}\)0.0163 & \textbf{2.9211}\({\pm}\)0.0155 & 1.0380\({\pm}\)0.0052 & 0.3707\({\pm}\)0.0017 \\
Evt.\ noise & LACE & \textbf{3.1696}\({\pm}\)0.1227 & \textbf{7.0194}\({\pm}\)0.0073 & \textbf{1.7481}\({\pm}\)0.0228 & 2.9206\({\pm}\)0.0259 & \textbf{1.0384}\({\pm}\)0.0086 & \textbf{0.3741}\({\pm}\)0.0019 \\
Hot pixels & EVIF & 2.8169\({\pm}\)0.0576 & 7.2129\({\pm}\)0.0139 & 1.8146\({\pm}\)0.0143 & \textbf{3.0615}\({\pm}\)0.0144 & 1.0334\({\pm}\)0.0050 & 0.3857\({\pm}\)0.0013 \\
Hot pixels & LACE & \textbf{2.7195}\({\pm}\)0.1282 & \textbf{7.2213}\({\pm}\)0.0023 & \textbf{1.8262}\({\pm}\)0.0193 & 3.0547\({\pm}\)0.0227 & \textbf{1.0342}\({\pm}\)0.0083 & \textbf{0.3882}\({\pm}\)0.0020 \\
\midrule
IR blur & EVIF & 3.0641\({\pm}\)0.0555 & 7.2479\({\pm}\)0.0072 & 1.7185\({\pm}\)0.0034 & 2.5469\({\pm}\)0.0102 & 1.0689\({\pm}\)0.0045 & 0.3507\({\pm}\)0.0017 \\
IR blur & LACE & \textbf{2.9663}\({\pm}\)0.0840 & \textbf{7.2483}\({\pm}\)0.0037 & \textbf{1.7294}\({\pm}\)0.0131 & \textbf{2.5497}\({\pm}\)0.0080 & \textbf{1.0712}\({\pm}\)0.0096 & \textbf{0.3544}\({\pm}\)0.0018 \\
Low light & EVIF & 2.0158\({\pm}\)0.0595 & \textbf{6.9423}\({\pm}\)0.0080 & \textbf{1.5974}\({\pm}\)0.0014 & 2.2385\({\pm}\)0.0150 & 1.2965\({\pm}\)0.0028 & 0.3912\({\pm}\)0.0038 \\
Low light & LACE & \textbf{1.8301}\({\pm}\)0.0538 & 6.9342\({\pm}\)0.0055 & 1.5932\({\pm}\)0.0062 & \textbf{2.2511}\({\pm}\)0.0137 & \textbf{1.3020}\({\pm}\)0.0048 & \textbf{0.3995}\({\pm}\)0.0023 \\
Overexp. & EVIF & 3.6104\({\pm}\)0.0486 & 6.7040\({\pm}\)0.0626 & 1.8104\({\pm}\)0.0026 & \textbf{3.8777}\({\pm}\)0.0927 & 0.9246\({\pm}\)0.0021 & 0.3423\({\pm}\)0.0010 \\
Overexp. & LACE & \textbf{3.5248}\({\pm}\)0.1620 & \textbf{6.7720}\({\pm}\)0.1413 & \textbf{1.8149}\({\pm}\)0.0067 & 3.8538\({\pm}\)0.2025 & \textbf{0.9248}\({\pm}\)0.0047 & \textbf{0.3455}\({\pm}\)0.0030 \\
\bottomrule
\end{tabular}
\caption{EVIF vs.\ LACE on all 4,863 held-out frames across clean inputs and six corruptions (Epoch~80, 3-seed mean\({\pm}\)sample standard deviation, SD; better in \textbf{bold}). Parameter-matched controls and \emph{LACE w/o Rel.} are summarized in Table~\ref{tab:comparator_summary}.}
\label{tab:robustness_comparison}
\end{table*}

\subsection{Multi-Scale Fusion Decoder}

The Common Evidence and Reliable Union Evidence branches remain explicitly separated before decoding:
\begin{equation}
    \widetilde{C}^s=\lambda_C C^s,
    \qquad
    \widetilde{J}^s=\lambda_J J^s,
\label{eq:branch-scales}
\end{equation}
where \(\lambda_C=\lambda_J=1.0\). Their explicit separation preserves an inspectable common--complementary decomposition and avoids an additional scalar preference before the learned branch merge. The weighted branches are concatenated and passed through a depthwise separable convolution, ReLU, and a \(1\times1\) projection:
\begin{equation}
    F_{\mathrm{fuse}}^s
    =
    \mathcal{M}_s([\widetilde{J}^s;\widetilde{C}^s]).
\label{eq:scale-fusion}
\end{equation}
The three fused scales are decoded with bilinear upsampling and channel-wise concatenation with the corresponding skip feature:
\begin{equation}
    I_{\mathrm{fuse}}
    =
    \mathcal{D}_{\mathrm{fuse}}
    \left(\{F_{\mathrm{fuse}}^s\}_{s=0}^{S-1}\right).
\label{eq:fusion-decoder}
\end{equation}
The decoder produces a one-channel image without an internal output sigmoid or clipping operation. The model additionally returns \(C^s\), \(J^s\), \(R_{\mathrm{ir}}^s\), and \(R_{\mathrm{vis}}^s\) for spatial inspection.

\subsection{Lattice-Inspired Consistency Regularization}

Let
\begin{equation}
    d_1(X,Y)=\frac{1}{|X|}\sum_i|X_i-Y_i|,
\label{eq:l1-distance}
\end{equation}
\begin{equation}
    r(X)=\frac{1}{|X|}\sum_i\max(0,X_i).
\label{eq:positive-residual}
\end{equation}
At each scale, the active consistency regularizer evaluates three residual groups: absorption, boundedness, and partial-order consistency. Exact idempotency (Equation~\eqref{eq:idempotency}) holds identically by construction with zero gradient and requires no active penalty (logged only as a read-only sanity diagnostic). Absorption is evaluated in both modality orders. Let
\begin{equation}
    \Pi=\{(\mathrm{ir},\mathrm{vis}),(\mathrm{vis},\mathrm{ir})\}.
\label{eq:modality-orders}
\end{equation}
Then
\begin{equation}
    \begin{array}{rcl}
    L_{\mathrm{abs}}^s
    &=&
    \displaystyle\sum_{(m,n)\in\Pi}
    d_1(E_m^s\wedge_{\tau}(E_m^s\vee_{\tau}E_n^s),E_m^s)
    \\[2pt]
    &&+
    \displaystyle\sum_{(m,n)\in\Pi}
    d_1(E_m^s\vee_{\tau}(E_m^s\wedge_{\tau}E_n^s),E_m^s)
    .
    \end{array}
\label{eq:absorption-loss}
\end{equation}
Boundedness penalizes common evidence above either input and joined evidence below either gated input:
\begin{equation}
    \begin{array}{rcl}
    L_{\mathrm{bnd}}^s
    &=&
    r(C^s-E_{\mathrm{ir}}^s)
    +r(C^s-E_{\mathrm{vis}}^s)
    \\[2pt]
    &&+
    r(\bar{E}_{\mathrm{ir}}^s-J^s)
    +r(\bar{E}_{\mathrm{vis}}^s-J^s).
    \end{array}
\label{eq:boundedness-loss}
\end{equation}
Because the operators are inward approximations, these quantities also include a smoothing residual of at most \(\tau/2\) per comparison; they act as soft consistency residuals rather than violations of strict lattice bounds. Partial-order consistency requires the common branch not to exceed the joined branch:
\begin{equation}
    L_{\mathrm{ord}}^s=r(C^s-J^s).
\label{eq:order-loss}
\end{equation}
The per-scale and final active lattice-inspired losses are
\begin{equation}
    L_{\mathrm{lat}}^s
    =
    L_{\mathrm{abs}}^s+
    L_{\mathrm{bnd}}^s+
    L_{\mathrm{ord}}^s,
    \qquad
    L_{\mathrm{lat}}
    =
    \frac{1}{S}\sum_{s=0}^{S-1}L_{\mathrm{lat}}^s.
\label{eq:lattice-loss}
\end{equation}

\subsection{Training Objective}

The image-fusion objective follows the intensity- and gradient-preservation loss used by SeaFusion \cite{tang2022seafusion}. Let \(G_x\) and \(G_y\) denote the horizontal and vertical Sobel kernels. The implemented gradient response is the anisotropic magnitude
\begin{equation}
    \mathcal{G}(X)
    =
    |G_x*X|+|G_y*X|,
\label{eq:gradient-response}
\end{equation}
and \(d_1\) is the mean absolute error defined above. The implemented fusion loss is
\begin{equation}
    \begin{array}{rcl}
    L_{\mathrm{fuse}}
    &=&
    d_1\!\left(
    I_{\mathrm{fuse}},
    \max(I_{\mathrm{vis}},I_{\mathrm{ir}})
    \right)
    \\[2pt]
    &&+
    10d_1\!\left(
    \mathcal{G}(I_{\mathrm{fuse}}),
    \max(\mathcal{G}(I_{\mathrm{vis}}),\mathcal{G}(I_{\mathrm{ir}}))
    \right).
    \end{array}
\label{eq:fusion-loss}
\end{equation}
Here, each maximum is evaluated element-wise.
The complete objective is
\begin{equation}
    L=L_{\mathrm{fuse}}+0.001L_{\mathrm{lat}}.
\label{eq:total-loss}
\end{equation}
Equation~\eqref{eq:total-loss} combines the fusion objective in Equation~\eqref{eq:fusion-loss} with the lattice regularizer in Equation~\eqref{eq:lattice-loss}.
Only the visible and infrared Fusion Encoders, Cross-Task Feature Alignment layers, three LACE Fusion Blocks, and Multi-Scale Fusion Decoder are optimized. Event Reconstruction and Event-Guided IR Deblurring are loaded from a pretrained checkpoint, excluded from optimization, and run without gradients. Trainable modules use AdamW with learning rate \(2\times10^{-4}\), \((\beta_1,\beta_2)=(0.9,0.99)\), and weight decay \(10^{-4}\).

\section{Experiments}

\subsection{Experimental Settings}

We follow EVIF's synthetic KAIST data path \cite{geng2024evif,hwang2015kaist} using a zero-leakage split of 25 training sequences (6,733 frames), 4 development sequences (1,309 frames), and 12 held-out test sequences (4,863 aligned frames; Task~1 fine-tuning excludes the holdout). EVIF, LACE, three parameter-matched simple controls (\emph{Concat-conv}, \emph{Spatial gating}, and \emph{Reliability-weighted attention}) and four independent from-scratch LACE ablations, share identical frozen Task~1 (Epoch~83) and Task~2 (Epoch~240) upstream checkpoints, train fusion modules independently from scratch for 80 epochs in FP32 with batch size 1 across seeds \(\{0,1,2\}\), and are evaluated strictly at fixed Epoch~80. Corruptions are injected only at inference using seed \(123+\text{frame\_idx}\): 30\% independent event-voxel entry dropout, Gaussian event noise (\(\sigma=0.03\)), 0.3\% spatial hot pixels (noise scale 0.5), \(7\times7\) infrared average blur, post-normalization infrared low-light scaling by 0.35, and clamping values above the infrared 80th percentile to the sample maximum. All evaluations compare outputs clipped to \([0,1]\), scaled by 255, and saved as \texttt{uint8} PNG without per-image min--max stretching against clean sharp VIS/IR ground truth; we report VIFB CE, EN, MI, AG, SSIM (two-source sum, ceiling 2.0), and Chen--Blum \(Q_{CB}\) \cite{zhang2020vifb,wang2004ssim,chen2009qcb}. Protocol details and metric definitions are provided in Appendix~A and~C--E.

\subsection{Main Result}

On clean inputs (Tables~\ref{tab:robustness_comparison}--\ref{tab:comparator_summary}), LACE reduces cross-entropy by 2.6\% over EVIF and improves MI, SSIM, and \(Q_{CB}\), while matching EN and preserving nearly identical sharpness. Under the frozen upstream, the parameter-matched controls stay competitive: \emph{Concat-conv} yields the sharpest gradients and slightly higher \(Q_{CB}\) with worse CE and SSIM, whereas \emph{Rel.-weighted attn.}\ attains the lowest CE and highest MI yet suffers the lowest SSIM and wider variance across seeds. On a dedicated RTX~5090 at \(512\times640\) (FP32, TF32 off), LACE uses about 130K active fusion parameters (matching the controls) versus 2.95M for EVIF, whose size largely reflects training-time MI estimators. Although the frozen upstream dominates end-to-end compute, LACE cuts fusion-operator FLOPs more than threefold and lowers median latency by 37.9\% with virtually unchanged peak memory.

\subsection{Robustness Overview}

\begin{figure*}[t]
\centering
\includegraphics[width=\textwidth]{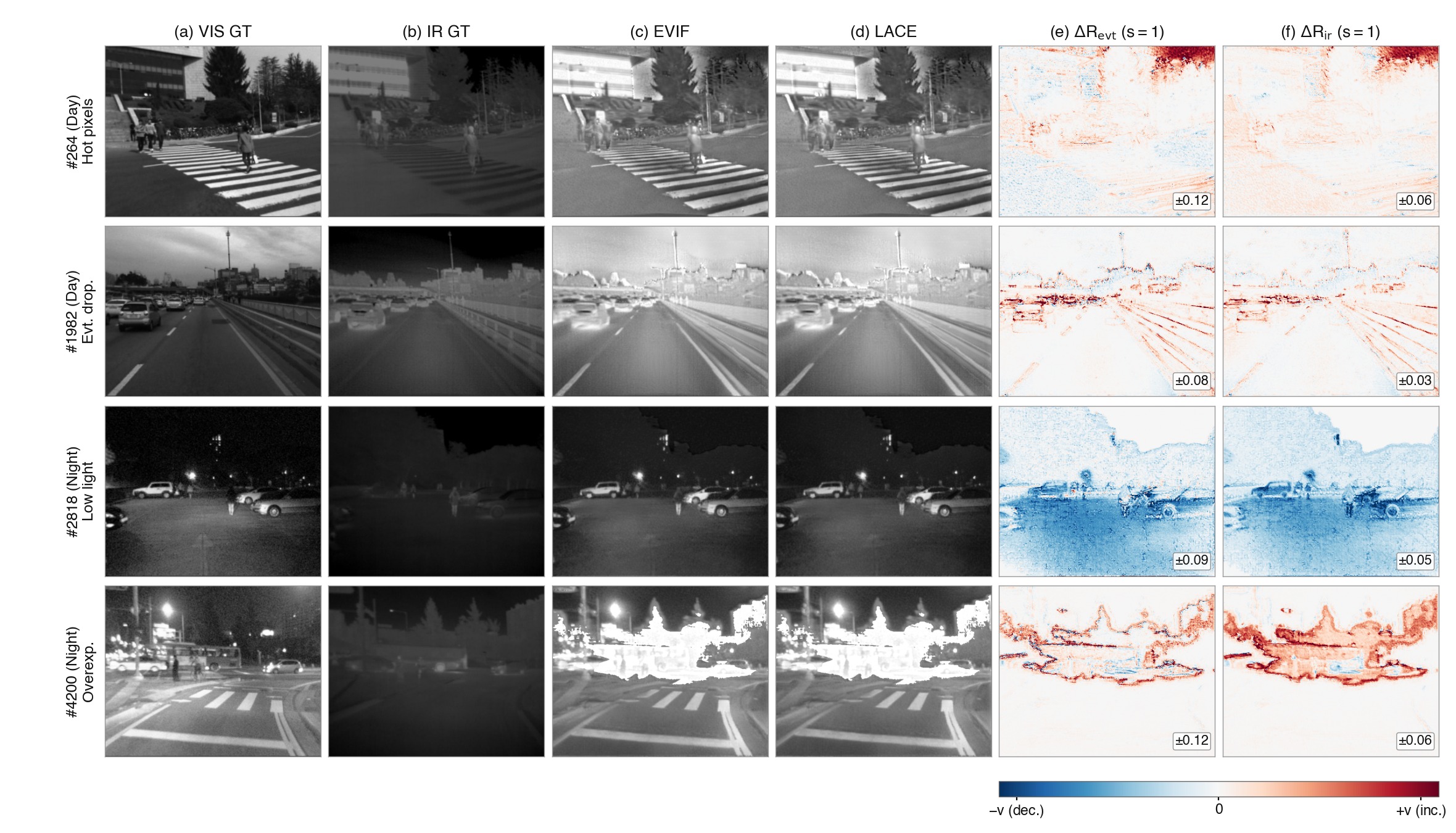}
\caption{Qualitative comparison on four held-out scenes (Epoch~80, seed~2) under two event and two IR corruptions: (a)--(b) clean VIS/IR GT; (c)--(d) corrupted-input EVIF and LACE outputs; (e)--(f) paired gate shifts \(\Delta R = R_{\mathrm{corrupt}} - R_{\mathrm{clean}}\) at \(s=1\) (\(256\times320\), blue decrease, red increase, \(\pm v\) per map).}
\label{fig:lace_result}
\end{figure*}

Tables~\ref{tab:robustness_comparison}--\ref{tab:comparator_summary} summarize fixed Epoch-80 results on clean inputs and six inference-time corruptions, grouped into \emph{Event Avg.\ (3)} and \emph{IR Avg.\ (3)}. Across both corrupted regimes, LACE outperforms EVIF on five of the six metrics, reducing cross-entropy by 3.2\% under event corruptions and 4.3\% under IR corruptions while achieving the highest SSIM, higher \(Q_{CB}\), and closely matched sharpness. The parameter-matched controls each reflect clear trade-offs: \emph{Concat-conv} yields slightly sharper gradients and leads marginally in \(Q_{CB}\) at the cost of worse CE and SSIM; \emph{Spatial gating} maintains competitive MI but trails in CE and \(Q_{CB}\); and \emph{Rel.-weighted attn.}\ achieves the lowest event CE and strong MI yet suffers the lowest SSIM with noticeably wider variance across seeds. Disabling the learned spatial gates (\emph{w/o Rel.}) degrades all six metrics in every group, confirming a steady, broad-based gain from gating.

\begin{table}[t]
\centering
\small
\setlength{\tabcolsep}{1.6pt}
\begin{tabular}{@{}lcccccc@{}}
\toprule
Method & CE\(\downarrow\) & EN\(\uparrow\) & MI\(\uparrow\) & AG\(\uparrow\) & SSIM\(\uparrow\) & \(Q_{CB}\uparrow\) \\
\midrule
\multicolumn{7}{@{}l}{\emph{Clean}} \\
LACE (ref.) & \underline{3.3828} & \textbf{7.2443} & 1.8451 & \underline{2.8843} & \textbf{1.0685} & \underline{0.3747} \\
Concat-conv & 3.4454 & 7.2402 & 1.8483 & \textbf{2.9486} & 1.0654 & \textbf{0.3762} \\
Spatial gate & 3.4676 & 7.2419 & \underline{1.8670} & 2.8662 & \underline{1.0669} & 0.3707 \\
Rel.\ attn. & \textbf{3.3282} & \underline{7.2420} & \textbf{1.8710} & 2.8587 & 1.0546 & 0.3713 \\
w/o Rel. & 3.4767 & 7.2393 & 1.8430 & 2.8674 & 1.0658 & 0.3714 \\
\midrule
\multicolumn{7}{@{}l}{\emph{Event Avg.\ (3)}} \\
LACE (ref.) & \underline{3.1336} & \textbf{7.1545} & 1.8058 & \underline{2.8687} & \textbf{1.0449} & \underline{0.3724} \\
Concat-conv & 3.2135 & 7.1444 & 1.8103 & \textbf{2.9315} & 1.0407 & \textbf{0.3730} \\
Spatial gate & 3.2258 & 7.1491 & \textbf{1.8289} & 2.8456 & \underline{1.0443} & 0.3682 \\
Rel.\ attn. & \textbf{3.1089} & 7.1391 & \underline{1.8287} & 2.8244 & 1.0319 & 0.3683 \\
w/o Rel. & 3.2316 & \underline{7.1503} & 1.8045 & 2.8496 & 1.0426 & 0.3684 \\
\midrule
\multicolumn{7}{@{}l}{\emph{IR Avg.\ (3)}} \\
LACE (ref.) & \textbf{2.7738} & \underline{6.9849} & 1.7125 & 2.8849 & \textbf{1.0993} & \underline{0.3665} \\
Concat-conv & 2.8338 & 6.9596 & 1.7111 & \underline{2.9501} & 1.0948 & \textbf{0.3670} \\
Spatial gate & 2.8199 & 6.9621 & \underline{1.7137} & 2.9342 & 1.0932 & 0.3616 \\
Rel.\ attn. & \underline{2.7916} & \textbf{6.9917} & \textbf{1.7151} & \textbf{2.9526} & 1.0845 & 0.3620 \\
w/o Rel. & 2.8117 & 6.9807 & 1.7095 & 2.8696 & \underline{1.0956} & 0.3642 \\
\bottomrule
\end{tabular}
\caption{Parameter-matched controls (\emph{Concat-conv}, \emph{Spatial gating}, \emph{Rel.-weighted attn.}) and \emph{LACE w/o Rel.} vs.\ \emph{LACE (ref.)} on 4,863 holdout frames (Epoch~80, 3-seed mean). Best is \textbf{bold}; second-best is \underline{underlined}.}
\label{tab:comparator_summary}
\end{table}

Under event-stream corruptions---voxel-entry dropout, Gaussian noise, and hot pixels---LACE and EVIF follow nearly identical degradation patterns. Dropout softens fine gradients and lowers \(Q_{CB}\) to a similar extent in both models, whereas Gaussian noise mainly reduces MI while leaving \(Q_{CB}\) almost unchanged. In contrast, hot pixels raise AG and \(Q_{CB}\) while lowering CE and SSIM; this shift comes from isolated impulse spikes inflating local gradients rather than genuine visual improvement. Paired gate audits over 3,000 held-out frames per corruption show that the event gates shift only marginally and perform near chance at localizing masked corrupted pixels, indicating that they act as soft spatial weights rather than voxel-corruption detectors.

Under IR corruptions, both models again show comparable trends while LACE stays ahead on most metrics. Average blur weakens sharpness and \(Q_{CB}\), whereas overexposure clamping creates steep transitions along saturated borders that inflate AG while hurting SSIM and \(Q_{CB}\). Likewise, low-light scaling lowers CE and raises SSIM and \(Q_{CB}\) through global intensity compression rather than improved visibility. Unlike the event branch, the IR spatial gates respond more systematically to broad intensity loss, decreasing over darkened regions at the intermediate scale and, more mildly, over overexposed areas at the coarsest scale. A clean-frame Sobel audit confirms that raw LACE matches EVIF in gradient strength and edge retention with slightly higher edge correlation, whereas Gaussian-smoothing EVIF steadily erodes sharpness and edge retention and eventually lowers \(Q_{CB}\). Complete 42-row tables, runtime costs, paired audits, and smoothing sweeps are provided in Appendix~F.

\subsection{Qualitative Evidence}

Figure~\ref{fig:lace_result} compares four day/night held-out scenes. On \#264, \#1982, and \#2818, LACE preserves thermal targets and visible edges on par with EVIF; under IR overexposure (\#4200), both saturate near bright skylines, while LACE exhibits stronger \(\Delta R\) modulation at attenuated/saturated IR borders (\#2818, \#4200) than under sparse event perturbations.

\subsection{Ablation Studies and Analysis}

\begin{table}[t]
\centering
\small
\setlength{\tabcolsep}{2.2pt}
\begin{tabular}{@{}lccccc@{}}
\toprule
Item & w/o \(L_{\mathrm{lat}}\) & w/o Rel. & w/o \(C\) & w/o \(J\) & LACE \\
\midrule
Spatial gates & \(\checkmark\) & \(\times\) & \(\checkmark\) & \(\checkmark\) & \(\checkmark\) \\
Meet \(C^s\) & \(\checkmark\) & \(\checkmark\) & \(\times\) & \(\checkmark\) & \(\checkmark\) \\
Join \(J^s\) & \(\checkmark\) & \(\checkmark\) & \(\checkmark\) & \(\times\) & \(\checkmark\) \\
Active \(L_{\mathrm{lat}}\) & \(\times\) & \(\checkmark\) & \(\checkmark\) & \(\checkmark\) & \(\checkmark\) \\
\midrule
CE\(\downarrow\) & 3.3320 & 3.4767 & \textbf{3.2949} & 3.5765 & 3.3828 \\
EN\(\uparrow\) & \textbf{7.2548} & 7.2393 & 7.2512 & 7.2364 & 7.2443 \\
MI\(\uparrow\) & \textbf{1.8500} & 1.8430 & 1.8460 & 1.8035 & 1.8451 \\
AG\(\uparrow\) & 2.9046 & 2.8674 & 2.8784 & \textbf{2.9178} & 2.8843 \\
SSIM\(\uparrow\) & 1.0687 & 1.0658 & \textbf{1.0756} & 1.0614 & 1.0685 \\
\(Q_{CB}\uparrow\) & 0.3754 & 0.3714 & \textbf{0.3773} & 0.3736 & 0.3747 \\
\bottomrule
\end{tabular}
\caption{Independent 80-epoch ablations on 4,863 clean frames (3-seed mean). Path ablations zero \(C^s\) or \(J^s\) before merging; best mean per row is \textbf{bold}.}
\label{tab:lace_ablation}
\end{table}

Table~\ref{tab:lace_ablation} isolates each component over three seeds at Epoch~80 (zeroing removed branches before merging; \emph{w/o Rel.}\ fixes gates to one). The union path \(J^s\) captures complementary detail; removing it (\emph{w/o \(J\)}) leaves only the conservative meet branch, causing the sharpest drops in CE, MI, and SSIM despite higher AG. Spatial gating balances both streams locally, and fixing it degrades all six metrics, echoing Table~\ref{tab:comparator_summary}. Conversely, the meet path \(C^s\) anchors shared structure: dropping it (\emph{w/o \(C\)}) lets \(J^s\) fit \(L_{\mathrm{fuse}}\) more aggressively for higher clean means, yet raises CE/\(Q_{CB}\) SD \(2\text{--}4\times\). Disabling the weak regularizer (\emph{w/o \(L_{\mathrm{lat}}\)}) slightly raises clean scores, showing that LACE relies mainly on its composition and gating. Gradient audits (Epochs~1, 20, 40, 80) show why: idempotency has zero gradient by construction, and the weighted regularizer yields gradients about \(10^6\times\) smaller than, and nearly orthogonal to, \(L_{\mathrm{fuse}}\). On the development set, the gate floor \(\rho\) and weight \(\lambda_{\mathrm{lat}}\) shift metrics modestly, whereas overly strong smoothing (\(\tau=10^{-2}\)) yields the worst CE and SSIM. Ablation SDs, gradient audits, and sensitivity tables are provided in Appendix~F.

\section{Conclusion}

We presented LACE, a lattice-inspired fusion module for EVIF combining learned spatial gates with explicit Soft Meet and Soft Join composition. Across 4,863 holdout frames (3 seeds, Epoch~80), LACE improves CE, MI, SSIM, and \(Q_{CB}\) over EVIF on clean, event, and IR splits while preserving sharpness and cutting latency by 37.9\%. Controls remain competitive, while ablations clarify each role: the union branch gathers complementary detail, gating adds steady gains, the meet branch stabilizes training, and the weak regularizer contributes negligibly. On this KAIST-derived split under single-modality corruptions and a frozen upstream, cross-dataset and downstream tasks remain future work.

\section*{Acknowledgments}
This work is supported by the National Natural Science Foundation of China (U24B20140, 62422601, 62506011), Fundamental and Interdisciplinary Disciplines Breakthrough Plan of the Ministry of Education of China (JYB2025XDXM108), Peking University Embodied Intelligence Joint Lab (JL-PKU-Robots-2025-003), Postdoctoral Fellowship Program and China Postdoctoral Science Foundation (GZB20250388).

\bibliography{aaai2027}

\clearpage
\twocolumn[{\centering\Large\bfseries Supplementary Material\par\vspace{1em}}]
\appendix
\setcounter{secnumdepth}{1}
\renewcommand{\thesection}{\Alph{section}}

\section{Scope, Data Split, and Upstream Provenance}

This supplement documents the 80-epoch evaluation protocol, providing a controlled comparison across baseline EVIF \cite{geng2024evif}, LACE, three parameter-matched simple fusion controls (\emph{Concat-conv}, \emph{Spatial gating}, and \emph{Reliability-weighted attention}, matching LACE's executed fusion-block parameter count within 0.2\%), and four independent from-scratch LACE ablations. It is not an external cross-dataset benchmark.

The evaluation protocol enforces a strict zero-leakage partition of all 41 KAIST-derived sequences: 25 training sequences (6,733 frames, \texttt{set00}--\texttt{set05}), 4 development sequences (1,309 aligned frames, \texttt{set07/V002} and \texttt{set08/V000--V002}, reserved strictly for validation logging and single-factor sensitivity checks), and 12 held-out test sequences (4,863 aligned frames, \texttt{set06}, \texttt{set07/V000--V001}, and \texttt{set09}--\texttt{set11}, plus a preselected 1,000-frame zero-inference slice). No model hyperparameter or checkpoint is selected using holdout metrics.

All 32 Task~3 runs share the same frozen upstream weights: Task~1 Event Reconstruction (Epoch~83, fine-tuned exclusively on the 25 training sequences with verified zero sequence overlap against the 4 development or 12 holdout sequences; inherited initialization weights record \texttt{sim\_eccv20} training and \texttt{hqfd} validation metadata, whereas sample-level verification of the external simulator pretraining would require the original authors' manifest) and Task~2 Event-Guided IR Deblurring (Epoch~240). All nine core model families train independently from scratch for 80 epochs across seeds \(\{0,1,2\}\) and evaluate strictly at fixed Epoch~80; reported three-seed standard deviations capture Task~3 optimization variance under this single shared upstream pair.

\section{Detailed LACE Formulation}

\subsection{Bounded Evidence and Learned Spatial Gates}

At scale \(s\in\{0,1,2\}\), aligned infrared and event-visible features \(F_{\mathrm{ir}}^s\) and \(F_{\mathrm{vis}}^s\) are projected into \((0,1)\):
\begin{equation}
E_m^s=\sigma(W_{e,m}^s*F_m^s+b_{e,m}^s),
\qquad m\in\{\mathrm{ir},\mathrm{vis}\}.
\label{eq:supp-evidence}
\end{equation}
Joint Spatial Gating processes both raw aligned features via a \(3\times3\) convolution, ReLU, and a \(1\times1\) convolution with two sigmoid outputs \(Q_m^s\), producing bounded spatial gates:
\begin{equation}
R_m^s=\rho+(1-\rho)Q_m^s,
\qquad \rho=0.70,
\label{eq:supp-reliability}
\end{equation}
with final output bias initialized to 2.0. Training starts near unity and prevents attenuation below 0.70. Because \(R_m^s\) is learned end-to-end solely through \(L_{\mathrm{fuse}}\), these maps represent learned spatial weights rather than calibrated probabilities or supervised corruption detectors.

\subsection{Shifted Soft Meet and Soft Join}

For element-wise tensors \(x\) and \(y\), LACE defines
\begin{align}
x\wedge_\tau y
&=\frac{1}{2}\left(x+y-\sqrt{(x-y)^2+\tau^2}+\tau\right),\\
x\vee_\tau y
&=\frac{1}{2}\left(x+y+\sqrt{(x-y)^2+\tau^2}-\tau\right),
\end{align}
with \(\tau=10^{-3}\). Both operators are symmetric and satisfy exact idempotency by construction (\(x\wedge_\tau x = x\), \(x\vee_\tau x = x\)), contributing identically zero optimization gradient. Letting \(a=\min(x,y)\), \(b=\max(x,y)\), \(d=b-a\geq0\), and \(\delta_\tau(d)=(\tau-(\sqrt{d^2+\tau^2}-d))/2\in[0,\tau/2]\), direct substitution yields the inward smooth bounds
\begin{equation}
a\leq x\wedge_\tau y\leq a+\frac{\tau}{2},
\qquad
b-\frac{\tau}{2}\leq x\vee_\tau y\leq b.
\label{eq:supp-inward-bounds}
\end{equation}
At finite smoothing \(\tau>0\), \(\wedge_\tau\) and \(\vee_\tau\) carry no general associativity guarantee.

\subsection{Common and Reliable Union Evidence (Four Architectural Levels)}

With gated evidence \(\bar E_m^s = R_m^s\odot E_m^s\), the two explicit decoder inputs are
\begin{align}
C^s
&=(E_{\mathrm{ir}}^s\wedge_\tau E_{\mathrm{vis}}^s)
\odot(R_{\mathrm{ir}}^s\wedge_\tau R_{\mathrm{vis}}^s),\\
J^s
&=\bar E_{\mathrm{ir}}^s\vee_\tau\bar E_{\mathrm{vis}}^s.
\end{align}
Because \(C^s\) computes meets on projected evidence and spatial gates separately prior to multiplication whereas \(J^s\) multiplies gates prior to joining, the two branches use different input transforms and are not strict algebraic meet/join operations acting on one shared input pair. Overall, LACE separates four explicit levels: (i)~the base shifted smooth operators (\(\wedge_\tau, \vee_\tau\)), (ii)~the gated branch rules (\(C^s, J^s\)), (iii)~the latent soft consistency residuals (\(L_{\mathrm{lat}}\)), and (iv)~the decoded image \(I_{\mathrm{fuse}}\), which carries no formal lattice guarantee.

\subsection{Lattice-Inspired Consistency Residuals}

Let \(d_1(X,Y)=|X|^{-1}\sum_i|X_i-Y_i|\) and \(r(X)=|X|^{-1}\sum_i\max(0,X_i)\). At each scale, the active regularizer evaluates three residual groups:
\begin{align}
L_{\mathrm{abs}}^s
&=\sum_{(m,n)}d_1(E_m^s\wedge_\tau(E_m^s\vee_\tau E_n^s),E_m^s)\nonumber\\
&\quad+\sum_{(m,n)}d_1(E_m^s\vee_\tau(E_m^s\wedge_\tau E_n^s),E_m^s),\\
L_{\mathrm{bnd}}^s
&=r(C^s-E_{\mathrm{ir}}^s)+r(C^s-E_{\mathrm{vis}}^s)\nonumber\\
&\quad+r(\bar E_{\mathrm{ir}}^s-J^s)+r(\bar E_{\mathrm{vis}}^s-J^s),\\
L_{\mathrm{ord}}^s&=r(C^s-J^s),
\end{align}
where \((m,n)\) ranges over \((\mathrm{ir},\mathrm{vis})\) and \((\mathrm{vis},\mathrm{ir})\). Because idempotency holds identically by construction with zero gradient, it requires no active penalty (the codebase records only a read-only floating-point sanity check):
\begin{equation}
L_{\mathrm{lat}}=\frac{1}{3}\sum_{s=0}^{2}
\left(L_{\mathrm{abs}}^s+L_{\mathrm{bnd}}^s+L_{\mathrm{ord}}^s\right).
\label{eq:supp-lattice-loss}
\end{equation}
By Equation~\eqref{eq:supp-inward-bounds}, each comparison can carry up to \(\tau/2\) smoothing residual, so Equation~\eqref{eq:supp-lattice-loss} acts as a soft latent consistency residual.

\section{Architecture and Optimization Details}

\begin{table}[t]
\centering
\small
\setlength{\tabcolsep}{4pt}
\begin{tabular}{p{0.32\columnwidth}p{0.60\columnwidth}}
\toprule
Component & Setting \\
\midrule
Fusion scales & 3 \\
Scale channels & 8, 16, 32 \\
Evidence projection & \(1\times1\) convolution + sigmoid \\
Spatial gating head & \(3\times3\) conv, ReLU, \(1\times1\) conv + sigmoid \\
Gate floor \(\rho\) & 0.70 \\
Gate output bias init & 2.0 \\
Soft-operator \(\tau\) & \(10^{-3}\) \\
Branch merge & depthwise separable conv + ReLU + \(1\times1\) conv \\
Decoder upsampling & bilinear \\
Trainable modules & fusion encoders, alignment, fusion block, decoder \\
Frozen modules & Event Reconstruction (Ep.\ 83) and IR Deblurring (Ep.\ 240) \\
\bottomrule
\end{tabular}
\caption{LACE implementation settings. Simple controls replace only the LACE fusion block while preserving encoders, alignment, and decoder; executed fusion parameters for EVIF include full-forward mutual-information auxiliary networks (distinct from the image-only decoder path).}
\label{tab:supp-architecture}
\end{table}

The fusion objective follows SeaFusion \cite{tang2022seafusion}:
\begin{align}
L_{\mathrm{fuse}}
&=d_1(I_{\mathrm{fuse}},\max(I_{\mathrm{vis}},I_{\mathrm{ir}}))\nonumber\\
&\quad+10\,d_1(\mathcal G(I_{\mathrm{fuse}}),
\max(\mathcal G(I_{\mathrm{vis}}),\mathcal G(I_{\mathrm{ir}}))),
\end{align}
where \(\mathcal G(X)=|G_x*X|+|G_y*X|\). Full LACE minimizes \(L=L_{\mathrm{fuse}}+0.001L_{\mathrm{lat}}\) with EVIF's mutual-information losses disabled; simple controls and \emph{w/o \(L_{\mathrm{lat}}\)} minimize \(L_{\mathrm{fuse}}\) directly, while EVIF retains its original losses.

\begin{table}[t]
\centering
\small
\setlength{\tabcolsep}{3.5pt}
\begin{tabular}{p{0.33\columnwidth}p{0.59\columnwidth}}
\toprule
Training item & Setting \\
\midrule
Numerical precision & FP32 (TF32 disabled) \\
Optimizer & AdamW \\
Learning rate & \(2\times10^{-4}\) \\
Betas & \((0.9,0.99)\) \\
Weight decay & \(10^{-4}\) \\
Scheduler & CosineAnnealingLR \\
Scheduler \(T_{\max}\) & \(10{,}000{,}000\) \\
Minimum learning rate & \(10^{-7}\) \\
Epochs & 80 \\
Batch size & 1 \\
Crop size & \(256\times256\) \\
Seeds & \(\{0,1,2\}\) (9 core); \(\{0\}\) (sensitivity) \\
Checkpoint period & 10 ep.\ (+ Ep.\ 1 for \texttt{lace\_seed\{0,1,2\}}) \\
Validation period & 10 epochs \\
Evaluation rule & Fixed Ep.\ 80 (min \texttt{val\_loss} logged) \\
\bottomrule
\end{tabular}
\caption{Shared Task-3 optimization protocol.}
\label{tab:supp-optimization}
\end{table}

Each run fixes Python, NumPy, and PyTorch random seeds to its assigned seed (\(\{0,1,2\}\)), enables deterministic cuDNN, disables cuDNN benchmarking, and applies random flips plus voxel noise (std 0.001, frac 1.0) and hot-pixel augmentation (std 0.1, max frac 0.001).

\section{Data Construction, Corruptions, and VIFB Metrics}

Separate canonical manifests govern all evaluations: \texttt{holdout\_all.txt} (4,863 frames), \texttt{holdout1000\_seed123.txt} (1,000-frame zero-inference slice), \texttt{development\_all1309.txt} (1,309 development frames), \texttt{gradient\_development8\_seed123.txt} (8 frames), \texttt{severity120\_seed123.txt} (120 frames), and \texttt{diagnostic20\_seed123.txt} (20 frames); verified SHA-256 digests are listed in the next section.
Events use 5 positive and 5 negative temporal bins (10 channels, \texttt{combined\_voxel\_channels=false}), history size 20, temporal interval 0.05, and skip size 15. Training uses \(256\times256\) crops; validation and testing use full resolution (\(512\times640\)). Outputs are clipped to \([0,1]\), scaled by 255, and saved as \texttt{uint8} PNG without per-frame min--max stretching.

\begin{table}[t]
\centering
\small
\setlength{\tabcolsep}{3.5pt}
\begin{tabular}{p{0.21\columnwidth}p{0.17\columnwidth}p{0.50\columnwidth}}
\toprule
Corruption & Stream & Implemented operation \\
\midrule
Event dropout & Event voxel & Independently zero 30\% of voxel entries \\
Event noise & Event voxel & Add Gaussian noise with \(\sigma=0.03\) \\
Hot pixels & Event voxel & Corrupt 0.3\% of spatial locations; noise scale 0.5 \\
IR blur & Infrared & \(7\times7\) average filter \\
IR low light & Infrared & Multiply normalized IR input by 0.35 \\
IR overexp. & Infrared & Clamp values above 80th pct.\ to sample max \\
\bottomrule
\end{tabular}
\caption{Inference-only corruption protocol (per-frame seed \(123+\text{frame\_idx}\)). Low-light scaling is applied strictly after per-sample min--max normalization.}
\label{tab:supp-corruptions}
\end{table}

Let \(A\), \(B\), and \(F\) denote clean sharp visible GT, infrared GT, and the 8-bit fused image under \texttt{vifb\_metrics.py} \cite{zhang2020vifb}:
\begin{itemize}
    \item \textbf{CE (\(\downarrow\))}: mean histogram divergence,\\
    \(\frac{1}{2}\sum_{X\in\{A,B\}}\sum_{p_X(i)p_F(i)>0}p_X(i)\log_2(p_X(i)/p_F(i))\).
    \item \textbf{EN (\(\uparrow\))}: \(-\sum_{p_F(i)>0}p_F(i)\log_2 p_F(i)\).
    \item \textbf{MI (\(\uparrow\))}: \(I(A;F)+I(B;F)\) (256-bin min--max quantized, natural log).
    \item \textbf{AG (\(\uparrow\))}: \([(H-1)(W-1)]^{-1}\sum_{i,j}\sqrt{(F_x(i,j)^2+F_y(i,j)^2)/2}\).
    \item \textbf{SSIM (\(\uparrow\))}: \(\mathrm{SSIM}(A,F)+\mathrm{SSIM}(B,F)\) (\(11\times11\) Gaussian, \(\sigma=1.5\); theoretical upper bound 2.0, so values above 1.0 are expected) \cite{wang2004ssim}.
    \item \textbf{\(Q_{CB}\) (\(\uparrow\))}: Chen--Blum quality using internal local contrast normalization \cite{chen2009qcb}.
\end{itemize}

\section{Computing Environment, Run Provenance, and Public Artifact}

\begin{table}[t]
\centering
\small
\setlength{\tabcolsep}{4pt}
\begin{tabular}{p{0.34\columnwidth}p{0.58\columnwidth}}
\toprule
Infrastructure Item & Recorded Cluster Specification \\
\midrule
GPU hardware & 3\(\times\) NVIDIA GeForce RTX 5090 (32,607 MiB each) \\
Container quota & 75 vCPUs / 270 GiB RAM (cgroup v2) \\
CPU model & Intel(R) Xeon(R) Platinum 8470Q \\
Operating system & Ubuntu 22.04.5 LTS (Linux 5.15.0-78/94-generic, x86\_64) \\
Driver/CUDA/cuDNN & 580.105.08 / 595.80 / CUDA 12.8 / cuDNN 9.19.0 (91900) \\
Python / PyTorch & Python~3.10.20 / PyTorch~2.11.0+cu128 \\
Core libraries & torchvision 0.26.0+cu128, torchaudio 2.11.0+cu128, numpy 2.2.6, scipy 1.15.3, pandas 2.3.3, pillow 12.2.0, scikit-image 0.25.2, opencv-python-headless 4.13.0, h5py 3.16.0, timm 1.0.27, einops 0.8.2, matplotlib 3.10.9, tqdm 4.68.2, info\_nce 0.1.4 \\
\bottomrule
\end{tabular}
\caption{Cluster environment across the three 3\(\times\)RTX~5090 nodes (\texttt{13918}/\texttt{47333}: kernel \texttt{5.15.0-78}, driver \texttt{580.105.08}; \texttt{32677}: \texttt{5.15.0-94}, \texttt{595.80}).}
\label{tab:supp-env}
\end{table}

Table~\ref{tab:supp-env} summarizes the cluster stack, and Table~\ref{tab:supp-provenance} lists the 32 80-epoch runs (142 evaluation cases, 568 shards) over shared frozen Task~1 (Epoch~83) and Task~2 (Epoch~240) checkpoints. Upon publication, the artifact provides code, dependency specs, SHA-256 manifests, template configs covering all 32 runs, 29 core pretrained checkpoints (Stages~1--2 plus all nine core families across three seeds at Epoch~80), VIFB unit tests, and evaluation/aggregation scripts under an MIT license (with third-party notices); precomputed result CSVs and raw third-party KAIST-EVIF data are not redistributed.

\noindent{\footnotesize\ttfamily\raggedright \textrm{\textbf{Verified SHA-256 digests:}}
split\_audit.json:~b964ecb5\allowbreak 27a6ef88\allowbreak 51065de8\allowbreak 43fa44d3\allowbreak 4f8f61a2\allowbreak 1f891fbc\allowbreak f78e20ff\allowbreak 5365b344;
model\_best.pth~(Task~2):~019f0b9c\allowbreak 27026936\allowbreak e5738c45\allowbreak c905b478\allowbreak 9fe9b5e5\allowbreak 5f0eacb7\allowbreak aa86fcd1\allowbreak 3710a4a6;
holdout\_all.txt:~cf81c231\allowbreak 5f3d6109\allowbreak 248fd728\allowbreak 4b1fb607\allowbreak ff46a5b0\allowbreak 308f0f96\allowbreak 7ab9a555\allowbreak 5915d2c2;
holdout1000\_seed123.txt:~87fd928b\allowbreak 90fd2e78\allowbreak 461f7cd6\allowbreak ea73a18a\allowbreak 5b910979\allowbreak 4060a191\allowbreak 91160f30\allowbreak 7aec762e;
development\_all1309.txt:~9cd05cb1\allowbreak 9ea8747d\allowbreak cdb7ccc5\allowbreak 3e9ba24b\allowbreak 3656ec75\allowbreak c7fba6ca\allowbreak 7b22c850\allowbreak 1cd11dc8;
gradient\_\allowbreak development8\_\allowbreak seed123.txt:~9dd04c8d\allowbreak 96000794\allowbreak 5dc08b4f\allowbreak 3fe5e607\allowbreak 754bab0d\allowbreak a44aa37d\allowbreak 2228dd55\allowbreak 502a1d58;
severity120\_seed123.txt:~5e368f47\allowbreak 305268dc\allowbreak 53d4b010\allowbreak c88fc817\allowbreak 43154c16\allowbreak 4f4f7e8e\allowbreak 3a656dac\allowbreak 27ce7d35;
diagnostic20\_seed123.txt:~32b1d65f\allowbreak c770e87f\allowbreak 7a4b0185\allowbreak 1a6f172d\allowbreak 7b51bfe3\allowbreak 8d8d5c06\allowbreak de3ba2f5\allowbreak 6e536919.\par}

\section{Supplementary Experimental Tables}

Tables~\ref{tab:supp-gradients}--\ref{tab:supp-ablation4863} and~\ref{tab:supp-provenance}--\ref{tab:supp-full-robustness} report the 3-seed gradient audit, smoothing sweep, 4,863-frame ablations, 32-run matrix, runtime cost, paired gate statistics, 1,000-frame slice, sensitivity, and 42-row holdout. For Table~\ref{tab:supp-paired}, coarser binary masks (\(256\times320\), \(128\times160\)) are downsampled via 4D \texttt{F.adaptive\_max\_pool2d} (\texttt{mask\_\allowbreak downsampling=\allowbreak "adaptive\_\allowbreak max\_\allowbreak pool2d"}) so sparse perturbations (0.3\% hot pixels) are preserved. Relative \(\Delta\%\) shifts are included in the released CSVs.

\begin{table}[t]
\centering
\small
\setlength{\tabcolsep}{2.2pt}
\begin{tabular}{ccccc}
\toprule
Ep. & \(\|g_{\mathrm{fuse}}\|_2\) & \(\|g_{\mathrm{lat}}\|_2\) & Ratio & Cos. \\
 & & (\(\times 10^{-6}\)) & (\(\times 10^{-6}\)) & \\
\midrule
1 & 3.16 \(\pm\) 1.28 & 0.69 \(\pm\) 0.57 & 0.33 \(\pm\) 0.35 & \(-\)0.01 \(\pm\) 0.04 \\
20 & 2.81 \(\pm\) 1.30 & 1.43 \(\pm\) 1.51 & 0.61 \(\pm\) 0.61 & \(-\)0.02 \(\pm\) 0.03 \\
40 & 3.42 \(\pm\) 1.44 & 0.94 \(\pm\) 0.58 & 0.29 \(\pm\) 0.15 & +0.02 \(\pm\) 0.02 \\
80 & 3.71 \(\pm\) 0.77 & 1.52 \(\pm\) 0.75 & 0.45 \(\pm\) 0.10 & \(-\)0.04 \(\pm\) 0.04 \\
\bottomrule
\end{tabular}
\caption{Read-only gradient audit (\texttt{lace\_seed\{0,1,2\}}, \texttt{all\_fusion\_trainable}, 8 dev frames = 96 passes); \(\|g_{\mathrm{lat}}\|_2=\|g(10^{-3}L_{\mathrm{lat}})\|_2\), \texttt{merge\_blocks} has zero \(L_{\mathrm{lat}}\) grad, \texttt{model\_unchanged\_all=true}, and idempotency has zero gradient by construction.}
\label{tab:supp-gradients}
\end{table}

\begin{table}[t]
\centering
\small
\setlength{\tabcolsep}{1.8pt}
\begin{tabular}{lccccc}
\toprule
Variant & AG \(\uparrow\) & Ret. & Corr. & SSIM \(\uparrow\) & \(Q_{CB}\) \(\uparrow\) \\
\midrule
EVIF (raw) & 2.8966 & 0.6519 & 0.7286 & 1.0670 & 0.3720 \\
EVIF+G(\(3,0.5\)) & 2.7270 & 0.6366 & 0.7291 & 1.0758 & 0.3743 \\
EVIF+G(\(5,1.0\)) & 2.3139 & 0.5809 & 0.7146 & 1.0929 & 0.3721 \\
EVIF+G(\(7,1.5\)) & 2.0177 & 0.5243 & 0.6894 & 1.1001 & 0.3638 \\
LACE (raw) & 2.8843 & 0.6503 & 0.7301 & 1.0685 & 0.3747 \\
\bottomrule
\end{tabular}
\caption{Source-referenced Sobel edge retention and multi-\(\sigma\) Gaussian smoothing sweep on 4,863 clean held-out frames (3-seed mean; \texttt{LACE+G} decays similarly to \texttt{AG} 2.7201 / 2.3142 / 2.0182).}
\label{tab:supp-edge-smoothing}
\end{table}

\begin{table}[!b]
\centering
\small
\setlength{\tabcolsep}{1.5pt}
\begin{tabular}{@{}lccccc@{}}
\toprule
Item & w/o \(L_{\mathrm{lat}}\) & w/o Rel. & w/o \(C\) & w/o \(J\) & LACE \\
\midrule
Gates \(R_m^s\) & \(\checkmark\) & \(\times\) & \(\checkmark\) & \(\checkmark\) & \(\checkmark\) \\
Meet \(C^s\) & \(\checkmark\) & \(\checkmark\) & \(\times\) & \(\checkmark\) & \(\checkmark\) \\
Join \(J^s\) & \(\checkmark\) & \(\checkmark\) & \(\checkmark\) & \(\times\) & \(\checkmark\) \\
Active \(L_{\mathrm{lat}}\) & \(\times\) & \(\checkmark\) & \(\checkmark\) & \(\checkmark\) & \(\checkmark\) \\
\midrule
CE\(\downarrow\) & \begin{tabular}[c]{@{}c@{}}3.3320\\\({\pm}\)0.0384\end{tabular} & \begin{tabular}[c]{@{}c@{}}3.4767\\\({\pm}\)0.0851\end{tabular} & \begin{tabular}[c]{@{}c@{}}\textbf{3.2949}\\\({\pm}\)0.1961\end{tabular} & \begin{tabular}[c]{@{}c@{}}3.5765\\\({\pm}\)0.1189\end{tabular} & \begin{tabular}[c]{@{}c@{}}3.3828\\\({\pm}\)0.0944\end{tabular} \\\addlinespace[2pt]
EN\(\uparrow\) & \begin{tabular}[c]{@{}c@{}}\textbf{7.2548}\\\({\pm}\)0.0026\end{tabular} & \begin{tabular}[c]{@{}c@{}}7.2393\\\({\pm}\)0.0060\end{tabular} & \begin{tabular}[c]{@{}c@{}}7.2512\\\({\pm}\)0.0108\end{tabular} & \begin{tabular}[c]{@{}c@{}}7.2364\\\({\pm}\)0.0022\end{tabular} & \begin{tabular}[c]{@{}c@{}}7.2443\\\({\pm}\)0.0019\end{tabular} \\\addlinespace[2pt]
MI\(\uparrow\) & \begin{tabular}[c]{@{}c@{}}\textbf{1.8500}\\\({\pm}\)0.0269\end{tabular} & \begin{tabular}[c]{@{}c@{}}1.8430\\\({\pm}\)0.0213\end{tabular} & \begin{tabular}[c]{@{}c@{}}1.8460\\\({\pm}\)0.0163\end{tabular} & \begin{tabular}[c]{@{}c@{}}1.8035\\\({\pm}\)0.0252\end{tabular} & \begin{tabular}[c]{@{}c@{}}1.8451\\\({\pm}\)0.0232\end{tabular} \\\addlinespace[2pt]
AG\(\uparrow\) & \begin{tabular}[c]{@{}c@{}}2.9046\\\({\pm}\)0.0134\end{tabular} & \begin{tabular}[c]{@{}c@{}}2.8674\\\({\pm}\)0.0104\end{tabular} & \begin{tabular}[c]{@{}c@{}}2.8784\\\({\pm}\)0.0149\end{tabular} & \begin{tabular}[c]{@{}c@{}}\textbf{2.9178}\\\({\pm}\)0.0055\end{tabular} & \begin{tabular}[c]{@{}c@{}}2.8843\\\({\pm}\)0.0219\end{tabular} \\\addlinespace[2pt]
SSIM\(\uparrow\) & \begin{tabular}[c]{@{}c@{}}1.0687\\\({\pm}\)0.0030\end{tabular} & \begin{tabular}[c]{@{}c@{}}1.0658\\\({\pm}\)0.0057\end{tabular} & \begin{tabular}[c]{@{}c@{}}\textbf{1.0756}\\\({\pm}\)0.0084\end{tabular} & \begin{tabular}[c]{@{}c@{}}1.0614\\\({\pm}\)0.0092\end{tabular} & \begin{tabular}[c]{@{}c@{}}1.0685\\\({\pm}\)0.0089\end{tabular} \\\addlinespace[2pt]
\(Q_{CB}\uparrow\) & \begin{tabular}[c]{@{}c@{}}0.3754\\\({\pm}\)0.0027\end{tabular} & \begin{tabular}[c]{@{}c@{}}0.3714\\\({\pm}\)0.0008\end{tabular} & \begin{tabular}[c]{@{}c@{}}\textbf{0.3773}\\\({\pm}\)0.0062\end{tabular} & \begin{tabular}[c]{@{}c@{}}0.3736\\\({\pm}\)0.0025\end{tabular} & \begin{tabular}[c]{@{}c@{}}0.3747\\\({\pm}\)0.0016\end{tabular} \\
\bottomrule
\end{tabular}
\caption{Independent 80-epoch from-scratch ablations on 4,863 clean held-out frames (3-seed mean over\({\pm}\)sample SD; all seeds retained). Path ablations zero \(C^s\) or \(J^s\) before merging while retaining operators in \(L_{\mathrm{lat}}\); best mean per row is \textbf{bold}.}
\label{tab:supp-ablation4863}
\end{table}

\begin{table*}[t]
\centering
\small
\setlength{\tabcolsep}{3.5pt}
\begin{tabular}{llp{0.38\textwidth}ccl}
\toprule
Group & Family & Run Names & Runs & Seeds & Evaluation Checkpoint \\
\midrule
Core & EVIF & \texttt{evif\_seed\{0,1,2\}} & 3 & \(\{0,1,2\}\) & Fixed Epoch 80 \\
Core & LACE & \texttt{lace\_seed\{0,1,2\}} & 3 & \(\{0,1,2\}\) & Fixed Ep.\ 80 (+ Ep.\ 1 grad.) \\
Core & Ablations & \texttt{no\_reg}, \texttt{no\_reliability}, \texttt{no\_meet}, \texttt{no\_join\_seed\{0,1,2\}} & 12 & \(\{0,1,2\}\) & Fixed Epoch 80 \\
Core & Controls & \texttt{concat}, \texttt{spatial\_gate}, \texttt{attention\_seed\{0,1,2\}} & 9 & \(\{0,1,2\}\) & Fixed Epoch 80 \\
Sensitivity & LACE variants & \texttt{sensitivity\_*\_seed0} & 5 & \(\{0\}\) & Fixed Epoch 80 \\
\bottomrule
\end{tabular}
\caption{80-epoch run matrix (32 independent from-scratch training runs, 142 evaluation cases, 568 shards) over shared frozen Task~1 (Epoch~83) and Task~2 (Epoch~240) checkpoints.}
\label{tab:supp-provenance}
\end{table*}

\begin{table*}[t]
\centering
\small
\setlength{\tabcolsep}{4pt}
\begin{tabular}{lccccc}
\toprule
Method & Fusion Params & Inf.\ GFLOPs & Total GFLOPs & Latency Mean / Med / P90 (ms) & VRAM (MiB) \\
\midrule
EVIF & 2,951,276 & 11,515.181 & 11,520.954 & 886.39 / 886.22 / 920.34 & 5,871.31 \\
LACE & 129,966 & 11,503.054 & 11,503.054 & 550.43 / 550.34 / 564.06 & 5,872.07 \\
Concat-conv & 129,750 & 11,502.965 & 11,502.965 & 561.85 / 561.44 / 576.17 & 5,873.31 \\
Spatial gating & 129,998 & 11,503.100 & 11,503.100 & 562.53 / 561.88 / 577.87 & 5,873.32 \\
Rel.-weighted attn. & 130,031 & 11,503.308 & 11,503.308 & 561.87 / 561.00 / 576.70 & 5,873.32 \\
\bottomrule
\end{tabular}
\caption{Executed active fusion parameters, operator-aware FLOPs (inference-essential vs.\ total forward), native GPU-resident latency, and peak VRAM measured on a dedicated RTX~5090 using \texttt{*\_seed2} Epoch-80 checkpoints (architecture metrics are weight-independent; FP32, TF32 off, batch size~1, \(512\times640\), 8 development frames, \texttt{warmup=16}, \texttt{repeats=20}, \texttt{unhandled\_heavy\_ops=[]}). Active fusion parameters equal shared encoder/decoder/alignment modules (97,704) plus the fusion operator (EVIF 71,828; LACE 32,262; Concat-conv 32,046; Spatial gating 32,294; Rel.-weighted attn.\ 32,327) plus training-time MI estimators present only in EVIF (2,781,744; 0 for others). End-to-end FLOPs are dominated by the shared frozen upstream (11,489.058~GFLOPs; shared alignment/decoder adds 10.918~GFLOPs), while fusion-operator FLOPs are 10.633~GFLOPs for EVIF versus 3.078~GFLOPs for LACE (Concat-conv 2.988, Spatial gating 3.123, Rel.-weighted attn.\ 3.331; EVIF additionally executes 4.572~GFLOPs for \(\mathrm{MI}_{\min}\) and 5.773~GFLOPs for post-decoder \(\mathrm{MI}_{\max}\)). The three LACE ablations (\emph{w/o Rel.}, \emph{w/o \(C\) path}, \emph{w/o \(J\) path}) match LACE's parameter count (129,966; operator 32,262) and FLOPs (11,503.054~GFLOPs; operator 3.078~GFLOPs), with 5,873.32~MiB peak VRAM and 560.83--565.16~ms median latency.}
\label{tab:supp-cost-flops}
\end{table*}

\begin{table*}[t]
\centering
\small
\setlength{\tabcolsep}{3.5pt}
\begin{tabular}{lccccc}
\toprule
Nominal Corruption & Mean \(\Delta R\) (Frame 95\% CI) & Cluster 95\% CI & DiD & Raw Mask AUROC & \(\Delta R\) Mask AUROC \\
\midrule
Event dropout (0.3) & \(-\)0.0007\ [\(-\)0.0008,\ \(-\)0.0006] & [\(-\)0.0011,\ \(-\)0.0002] & +0.0001 & 0.3690 & 0.4974 \\
Event noise (\(\sigma=0.03\)) & +0.0071\ [+0.0069,\ +0.0073] & [+0.0055,\ +0.0088] & -- & -- & -- \\
Hot pixels (0.3\%) & +0.0073\ [+0.0071,\ +0.0076] & [+0.0054,\ +0.0090] & +0.0004 & 0.4937 & 0.4936 \\
IR blur (\(7\times7\)) & \(-\)0.0022\ [\(-\)0.0023,\ \(-\)0.0021] & [\(-\)0.0033,\ \(-\)0.0012] & \(-\)0.0026 & 0.1929 & 0.6018 \\
IR low light (0.35) & \(-\)0.0127\ [\(-\)0.0130,\ \(-\)0.0124] & [\(-\)0.0139,\ \(-\)0.0116] & \(-\)0.0135 & 0.2975 & 0.8072 \\
IR overexposure (80th pct.) & +0.0055\ [+0.0053,\ +0.0056] & [+0.0040,\ +0.0071] & +0.0067 & 0.3180 & 0.3650 \\
\bottomrule
\end{tabular}
\caption{Pooled 3-seed paired Clean-vs.-Corrupt raw gate audit at \(s=1\) (\(256\times320\), \(n=3{,}000\), perturbed modality; -- = no sparse mask). At \(s\in\{0,2\}\), event \(\Delta R\) AUROCs stay \(0.4880\text{--}0.5003\) and \(s=2\) overexposure yields \(\Delta R=-0.0112\) (AUROC \(0.6341\)).}
\label{tab:supp-paired}
\end{table*}

\begin{table*}[t]
\centering
\small
\setlength{\tabcolsep}{2.8pt}
\begin{tabular}{lcccccc}
\toprule
Method Family (Seeds \(\{0,1,2\}\)) & CE \(\downarrow\) & EN \(\uparrow\) & MI \(\uparrow\) & AG \(\uparrow\) & SSIM \(\uparrow\) & \(Q_{CB}\) \(\uparrow\) \\
\midrule
EVIF & 3.4314\({\pm}\)0.0463 & 7.2447\({\pm}\)0.0074 & 1.8343\({\pm}\)0.0020 & 2.9007\({\pm}\)0.0189 & 1.0668\({\pm}\)0.0052 & 0.3727\({\pm}\)0.0024 \\
LACE & 3.3384\({\pm}\)0.0903 & 7.2448\({\pm}\)0.0023 & 1.8389\({\pm}\)0.0227 & 2.8887\({\pm}\)0.0219 & 1.0683\({\pm}\)0.0089 & 0.3754\({\pm}\)0.0016 \\
Concat-conv & 3.3970\({\pm}\)0.0202 & 7.2402\({\pm}\)0.0099 & 1.8420\({\pm}\)0.0161 & 2.9531\({\pm}\)0.0131 & 1.0651\({\pm}\)0.0010 & 0.3770\({\pm}\)0.0002 \\
Spatial gating & 3.4229\({\pm}\)0.0542 & 7.2424\({\pm}\)0.0012 & 1.8608\({\pm}\)0.0257 & 2.8705\({\pm}\)0.0205 & 1.0666\({\pm}\)0.0012 & 0.3713\({\pm}\)0.0009 \\
Rel.-weighted attn. & 3.2875\({\pm}\)0.0925 & 7.2413\({\pm}\)0.0048 & 1.8647\({\pm}\)0.0169 & 2.8625\({\pm}\)0.0130 & 1.0546\({\pm}\)0.0290 & 0.3719\({\pm}\)0.0033 \\
\midrule
LACE w/o \(L_{\mathrm{lat}}\) & 3.2900\({\pm}\)0.0389 & 7.2551\({\pm}\)0.0025 & 1.8436\({\pm}\)0.0264 & 2.9091\({\pm}\)0.0136 & 1.0685\({\pm}\)0.0030 & 0.3761\({\pm}\)0.0028 \\
LACE w/o Rel. & 3.4334\({\pm}\)0.0866 & 7.2398\({\pm}\)0.0061 & 1.8370\({\pm}\)0.0213 & 2.8713\({\pm}\)0.0104 & 1.0656\({\pm}\)0.0057 & 0.3720\({\pm}\)0.0008 \\
LACE w/o \(C\) path & 3.2536\({\pm}\)0.1887 & 7.2519\({\pm}\)0.0100 & 1.8395\({\pm}\)0.0161 & 2.8827\({\pm}\)0.0149 & 1.0754\({\pm}\)0.0084 & 0.3780\({\pm}\)0.0062 \\
LACE w/o \(J\) path & 3.5320\({\pm}\)0.1154 & 7.2378\({\pm}\)0.0023 & 1.7976\({\pm}\)0.0244 & 2.9229\({\pm}\)0.0057 & 1.0611\({\pm}\)0.0092 & 0.3743\({\pm}\)0.0025 \\
\bottomrule
\end{tabular}
\caption{Clean evaluation on the 1,000-frame zero-inference holdout slice (\texttt{holdout1000\_seed123.txt}, fixed Epoch~80, 3-seed mean \(\pm\) sample SD; all seeds retained).}
\label{tab:supp-slice1000}
\end{table*}

\begin{table*}[t]
\centering
\small
\setlength{\tabcolsep}{3.5pt}
\begin{tabular}{lccccccc}
\toprule
Configuration (Seed~0) & Varied Factor & CE \(\downarrow\) & EN \(\uparrow\) & MI \(\uparrow\) & AG \(\uparrow\) & SSIM \(\uparrow\) & \(Q_{CB}\) \(\uparrow\) \\
\midrule
\texttt{sensitivity\_reliability\_floor\_0.5} & \(\rho=0.50\) & 3.9346 & 7.2023 & 1.6679 & 3.6047 & 1.0703 & 0.3617 \\
\texttt{lace\_seed0} (default) & \(\rho=0.70,\tau=10^{-3},\lambda=10^{-3}\) & 3.8633 & 7.2239 & 1.7214 & 3.5711 & 1.0736 & 0.3616 \\
\texttt{sensitivity\_reliability\_floor\_0.9} & \(\rho=0.90\) & 3.8427 & 7.2079 & 1.6485 & 3.5529 & 1.0820 & 0.3630 \\
\texttt{sensitivity\_tau\_0.0001} & \(\tau=10^{-4}\) & 3.8854 & 7.2150 & 1.6701 & 3.5143 & 1.0716 & 0.3611 \\
\texttt{sensitivity\_tau\_0.01} & \(\tau=10^{-2}\) & 4.0092 & 7.2005 & 1.6791 & 3.6228 & 1.0684 & 0.3615 \\
\texttt{no\_reg\_seed0} & \(\lambda_{\mathrm{lat}}=0\) & 3.6999 & 7.2405 & 1.6970 & 3.6485 & 1.0776 & 0.3651 \\
\texttt{sensitivity\_lambda\_0.01} & \(\lambda_{\mathrm{lat}}=10^{-2}\) & 3.7626 & 7.2328 & 1.7224 & 3.6137 & 1.0863 & 0.3652 \\
\bottomrule
\end{tabular}
\caption{Single-factor hyperparameter sensitivity on 1,309 development frames (\texttt{development\_all1309.txt}, seed~0, fixed Epoch~80). Primary settings were fixed prior to holdout evaluation.}
\label{tab:supp-sensitivity}
\end{table*}

\begin{table*}[t]
\centering
\small
\setlength{\tabcolsep}{2.8pt}
\begin{tabular}{llcccccc}
\toprule
Condition & Method & CE \(\downarrow\) & EN \(\uparrow\) & MI \(\uparrow\) & AG \(\uparrow\) & SSIM \(\uparrow\) & \(Q_{CB}\) \(\uparrow\) \\
\midrule
Clean & EVIF & 3.4730\({\pm}\)0.0460 & 7.2443\({\pm}\)0.0075 & 1.8403\({\pm}\)0.0016 & 2.8966\({\pm}\)0.0190 & 1.0670\({\pm}\)0.0052 & 0.3720\({\pm}\)0.0024 \\
Clean & LACE & 3.3828\({\pm}\)0.0944 & 7.2443\({\pm}\)0.0019 & 1.8451\({\pm}\)0.0232 & 2.8843\({\pm}\)0.0219 & 1.0685\({\pm}\)0.0089 & 0.3747\({\pm}\)0.0016 \\
Clean & Concat-conv & 3.4454\({\pm}\)0.0232 & 7.2402\({\pm}\)0.0097 & 1.8483\({\pm}\)0.0160 & 2.9486\({\pm}\)0.0130 & 1.0654\({\pm}\)0.0010 & 0.3762\({\pm}\)0.0002 \\
Clean & Spatial gating & 3.4676\({\pm}\)0.0570 & 7.2419\({\pm}\)0.0022 & 1.8670\({\pm}\)0.0257 & 2.8662\({\pm}\)0.0207 & 1.0669\({\pm}\)0.0012 & 0.3707\({\pm}\)0.0009 \\
Clean & Rel.-weighted attn. & 3.3282\({\pm}\)0.0977 & 7.2420\({\pm}\)0.0040 & 1.8710\({\pm}\)0.0177 & 2.8587\({\pm}\)0.0135 & 1.0546\({\pm}\)0.0294 & 0.3713\({\pm}\)0.0033 \\
Clean & LACE w/o Rel. & 3.4767\({\pm}\)0.0851 & 7.2393\({\pm}\)0.0060 & 1.8430\({\pm}\)0.0213 & 2.8674\({\pm}\)0.0104 & 1.0658\({\pm}\)0.0057 & 0.3714\({\pm}\)0.0008 \\
\midrule
Evt.\ drop. & EVIF & 3.6062\({\pm}\)0.0439 & 7.2210\({\pm}\)0.0064 & 1.8386\({\pm}\)0.0020 & 2.6453\({\pm}\)0.0216 & 1.0607\({\pm}\)0.0052 & 0.3514\({\pm}\)0.0029 \\
Evt.\ drop. & LACE & 3.5117\({\pm}\)0.0945 & 7.2227\({\pm}\)0.0012 & 1.8432\({\pm}\)0.0226 & 2.6308\({\pm}\)0.0238 & 1.0623\({\pm}\)0.0090 & 0.3548\({\pm}\)0.0016 \\
Evt.\ drop. & Concat-conv & 3.5825\({\pm}\)0.0225 & 7.2154\({\pm}\)0.0118 & 1.8460\({\pm}\)0.0154 & 2.6906\({\pm}\)0.0122 & 1.0596\({\pm}\)0.0007 & 0.3565\({\pm}\)0.0003 \\
Evt.\ drop. & Spatial gating & 3.5935\({\pm}\)0.0684 & 7.2200\({\pm}\)0.0022 & 1.8628\({\pm}\)0.0271 & 2.6139\({\pm}\)0.0194 & 1.0610\({\pm}\)0.0016 & 0.3502\({\pm}\)0.0012 \\
Evt.\ drop. & Rel.-weighted attn. & 3.4713\({\pm}\)0.0753 & 7.2152\({\pm}\)0.0045 & 1.8734\({\pm}\)0.0200 & 2.6028\({\pm}\)0.0169 & 1.0540\({\pm}\)0.0221 & 0.3515\({\pm}\)0.0029 \\
Evt.\ drop. & LACE w/o Rel. & 3.6113\({\pm}\)0.1065 & 7.2184\({\pm}\)0.0037 & 1.8396\({\pm}\)0.0219 & 2.6162\({\pm}\)0.0109 & 1.0601\({\pm}\)0.0056 & 0.3512\({\pm}\)0.0012 \\
\midrule
Evt.\ noise & EVIF & 3.2915\({\pm}\)0.0568 & 7.0050\({\pm}\)0.0186 & 1.7389\({\pm}\)0.0163 & 2.9211\({\pm}\)0.0155 & 1.0380\({\pm}\)0.0052 & 0.3707\({\pm}\)0.0017 \\
Evt.\ noise & LACE & 3.1696\({\pm}\)0.1227 & 7.0194\({\pm}\)0.0073 & 1.7481\({\pm}\)0.0228 & 2.9206\({\pm}\)0.0259 & 1.0384\({\pm}\)0.0086 & 0.3741\({\pm}\)0.0019 \\
Evt.\ noise & Concat-conv & 3.2623\({\pm}\)0.0652 & 7.0062\({\pm}\)0.0200 & 1.7531\({\pm}\)0.0280 & 2.9854\({\pm}\)0.0254 & 1.0328\({\pm}\)0.0022 & 0.3741\({\pm}\)0.0014 \\
Evt.\ noise & Spatial gating & 3.2800\({\pm}\)0.0792 & 7.0101\({\pm}\)0.0010 & 1.7725\({\pm}\)0.0320 & 2.8926\({\pm}\)0.0182 & 1.0382\({\pm}\)0.0019 & 0.3697\({\pm}\)0.0007 \\
Evt.\ noise & Rel.-weighted attn. & 3.1505\({\pm}\)0.0890 & 6.9961\({\pm}\)0.0303 & 1.7687\({\pm}\)0.0183 & 2.8615\({\pm}\)0.0473 & 1.0228\({\pm}\)0.0319 & 0.3692\({\pm}\)0.0013 \\
Evt.\ noise & LACE w/o Rel. & 3.2805\({\pm}\)0.0963 & 7.0147\({\pm}\)0.0090 & 1.7452\({\pm}\)0.0286 & 2.9006\({\pm}\)0.0135 & 1.0359\({\pm}\)0.0066 & 0.3692\({\pm}\)0.0005 \\
\midrule
Hot pixels & EVIF & 2.8169\({\pm}\)0.0576 & 7.2129\({\pm}\)0.0139 & 1.8146\({\pm}\)0.0143 & 3.0615\({\pm}\)0.0144 & 1.0334\({\pm}\)0.0050 & 0.3857\({\pm}\)0.0013 \\
Hot pixels & LACE & 2.7195\({\pm}\)0.1282 & 7.2213\({\pm}\)0.0023 & 1.8262\({\pm}\)0.0193 & 3.0547\({\pm}\)0.0227 & 1.0342\({\pm}\)0.0083 & 0.3882\({\pm}\)0.0020 \\
Hot pixels & Concat-conv & 2.7957\({\pm}\)0.0590 & 7.2116\({\pm}\)0.0141 & 1.8316\({\pm}\)0.0212 & 3.1186\({\pm}\)0.0248 & 1.0297\({\pm}\)0.0026 & 0.3884\({\pm}\)0.0006 \\
Hot pixels & Spatial gating & 2.8038\({\pm}\)0.0680 & 7.2171\({\pm}\)0.0013 & 1.8513\({\pm}\)0.0232 & 3.0302\({\pm}\)0.0187 & 1.0338\({\pm}\)0.0023 & 0.3845\({\pm}\)0.0006 \\
Hot pixels & Rel.-weighted attn. & 2.7050\({\pm}\)0.0696 & 7.2060\({\pm}\)0.0187 & 1.8439\({\pm}\)0.0218 & 3.0089\({\pm}\)0.0300 & 1.0190\({\pm}\)0.0300 & 0.3843\({\pm}\)0.0019 \\
Hot pixels & LACE w/o Rel. & 2.8030\({\pm}\)0.0745 & 7.2178\({\pm}\)0.0043 & 1.8287\({\pm}\)0.0222 & 3.0320\({\pm}\)0.0140 & 1.0318\({\pm}\)0.0066 & 0.3847\({\pm}\)0.0005 \\
\midrule
IR blur & EVIF & 3.0641\({\pm}\)0.0555 & 7.2479\({\pm}\)0.0072 & 1.7185\({\pm}\)0.0034 & 2.5469\({\pm}\)0.0102 & 1.0689\({\pm}\)0.0045 & 0.3507\({\pm}\)0.0017 \\
IR blur & LACE & 2.9663\({\pm}\)0.0840 & 7.2483\({\pm}\)0.0037 & 1.7294\({\pm}\)0.0131 & 2.5497\({\pm}\)0.0080 & 1.0712\({\pm}\)0.0096 & 0.3544\({\pm}\)0.0018 \\
IR blur & Concat-conv & 3.0578\({\pm}\)0.0189 & 7.2436\({\pm}\)0.0111 & 1.7247\({\pm}\)0.0088 & 2.5938\({\pm}\)0.0264 & 1.0685\({\pm}\)0.0021 & 0.3554\({\pm}\)0.0014 \\
IR blur & Spatial gating & 2.9921\({\pm}\)0.0871 & 7.2446\({\pm}\)0.0031 & 1.7366\({\pm}\)0.0108 & 2.5218\({\pm}\)0.0245 & 1.0683\({\pm}\)0.0019 & 0.3507\({\pm}\)0.0008 \\
IR blur & Rel.-weighted attn. & 3.0853\({\pm}\)0.1978 & 7.2456\({\pm}\)0.0046 & 1.7268\({\pm}\)0.0075 & 2.5260\({\pm}\)0.0269 & 1.0549\({\pm}\)0.0325 & 0.3465\({\pm}\)0.0092 \\
IR blur & LACE w/o Rel. & 2.9521\({\pm}\)0.1225 & 7.2453\({\pm}\)0.0072 & 1.7282\({\pm}\)0.0121 & 2.5381\({\pm}\)0.0145 & 1.0669\({\pm}\)0.0057 & 0.3536\({\pm}\)0.0032 \\
\midrule
Low light & EVIF & 2.0158\({\pm}\)0.0595 & 6.9423\({\pm}\)0.0080 & 1.5974\({\pm}\)0.0014 & 2.2385\({\pm}\)0.0150 & 1.2965\({\pm}\)0.0028 & 0.3912\({\pm}\)0.0038 \\
Low light & LACE & 1.8301\({\pm}\)0.0538 & 6.9342\({\pm}\)0.0055 & 1.5932\({\pm}\)0.0062 & 2.2511\({\pm}\)0.0137 & 1.3020\({\pm}\)0.0048 & 0.3995\({\pm}\)0.0023 \\
Low light & Concat-conv & 1.8536\({\pm}\)0.0742 & 6.9314\({\pm}\)0.0130 & 1.5890\({\pm}\)0.0030 & 2.2790\({\pm}\)0.0117 & 1.2972\({\pm}\)0.0029 & 0.3999\({\pm}\)0.0034 \\
Low light & Spatial gating & 1.8954\({\pm}\)0.0641 & 6.9378\({\pm}\)0.0127 & 1.5981\({\pm}\)0.0037 & 2.2358\({\pm}\)0.0061 & 1.2951\({\pm}\)0.0042 & 0.3933\({\pm}\)0.0006 \\
Low light & Rel.-weighted attn. & 1.8535\({\pm}\)0.1017 & 6.9280\({\pm}\)0.0189 & 1.5992\({\pm}\)0.0054 & 2.2147\({\pm}\)0.0138 & 1.2951\({\pm}\)0.0105 & 0.3956\({\pm}\)0.0037 \\
Low light & LACE w/o Rel. & 1.8806\({\pm}\)0.1768 & 6.9397\({\pm}\)0.0114 & 1.5921\({\pm}\)0.0007 & 2.2368\({\pm}\)0.0048 & 1.2957\({\pm}\)0.0016 & 0.3961\({\pm}\)0.0044 \\
\midrule
Overexp. & EVIF & 3.6104\({\pm}\)0.0486 & 6.7040\({\pm}\)0.0626 & 1.8104\({\pm}\)0.0026 & 3.8777\({\pm}\)0.0927 & 0.9246\({\pm}\)0.0021 & 0.3423\({\pm}\)0.0010 \\
Overexp. & LACE & 3.5248\({\pm}\)0.1620 & 6.7720\({\pm}\)0.1413 & 1.8149\({\pm}\)0.0067 & 3.8538\({\pm}\)0.2025 & 0.9248\({\pm}\)0.0047 & 0.3455\({\pm}\)0.0030 \\
Overexp. & Concat-conv & 3.5899\({\pm}\)0.0338 & 6.7037\({\pm}\)0.0246 & 1.8195\({\pm}\)0.0101 & 3.9775\({\pm}\)0.0506 & 0.9189\({\pm}\)0.0022 & 0.3456\({\pm}\)0.0005 \\
Overexp. & Spatial gating & 3.5721\({\pm}\)0.0711 & 6.7038\({\pm}\)0.0168 & 1.8065\({\pm}\)0.0263 & 4.0449\({\pm}\)0.0091 & 0.9161\({\pm}\)0.0031 & 0.3407\({\pm}\)0.0021 \\
Overexp. & Rel.-weighted attn. & 3.4359\({\pm}\)0.0978 & 6.8015\({\pm}\)0.0738 & 1.8193\({\pm}\)0.0153 & 4.1172\({\pm}\)0.0423 & 0.9034\({\pm}\)0.0287 & 0.3438\({\pm}\)0.0031 \\
Overexp. & LACE w/o Rel. & 3.6025\({\pm}\)0.0729 & 6.7570\({\pm}\)0.1027 & 1.8082\({\pm}\)0.0172 & 3.8339\({\pm}\)0.1160 & 0.9243\({\pm}\)0.0023 & 0.3429\({\pm}\)0.0017 \\
\bottomrule
\end{tabular}
\caption{Complete 42-row comparison on all 4,863 held-out frames at fixed Epoch~80 across all six families and Clean plus six corruptions (3-seed mean \(\pm\) sample SD; all seeds retained).}
\label{tab:supp-full-robustness}
\end{table*}

\end{document}